# TLS: Transitional Limit Surface Theory for Modeling Frictional Contact during Incipient Slip

Mingxuan Li, Tiemin Li, and Yao Jiang

***Abstract*—Robotic grasping and in-hand manipulation with compliant fingertips typically enter an incipient-slip regime before macro slip, where part of the contact sticks while the remainder slips. The classical limit surface (LS) bounds the admissible frictional wrenches before macro slip but does not specify the extent of partial slip at an interior wrench. This article proposes the transitional limit surface (TLS) for compliant contacts with near-circular contact regions and axisymmetric pressure distributions. TLS represents a continuous family of frictional wrench envelopes parameterized by the incipient slip degree $\beta$. As the stick region vanishes, TLS converges to the classical LS. We derive a semi-analytical model for Hertzian elastic contact under coupled tangential–torsional loading, compute theoretical TLS samples with an accelerated projected-gradient solver, and fit practical ellipsoidal and quartic models for online use. Finite-element simulations and robot experiments evaluate the model. The predicted force limit of ellipsoidal TLS was within 20% of its calibrated reference at 70.1% of the 4,950 partial-slip observations. The median relative error was 10.3% for TLS and 28.6% for classical LS. Results show that TLS can estimate the macro-slip friction limit from partial-slip observations or estimate the incipient slip degree from the measured wrench.**

***Index Terms*—Contact modeling, grasp stability, incipient slip, limit surface, tactile sensing**

## I. INTRODUCTION

FRICTIONAL contact plays a pivotal role in the interaction between robots and environments [1]. In applications such as in-hand manipulation [2], [3], object dragging and pushing [4], [5], and ground contact during locomotion [6], frictional contact models can improve task success and efficiency. For robotic grasping, such models relate object properties and contact conditions to wrench transmission and grasp quality [7], and can also be combined with data-driven methods [8].

For planar contact modeling, the well-established ***limit surface (LS)*** theory has been widely adopted [9]–[11]. Under Coulomb friction, the LS characterizes the frictional wrench boundary for a given contact geometry, and is often approximated by an ellipse or ellipsoid [12], [13]. With known interface properties, the LS can estimate friction limits for stable grasping [14], [15], and has been extended to viscoelastic [16], non-planar [17], and dynamic friction [18].

When a robot grasps an unfamiliar object, the coefficient of friction is often unknown. In that case, identifying the classical LS boundary typically requires wrench measurements at the onset of macro slip. The remaining load margin therefore cannot be read from the measured wrench. Local slip can already occur inside this boundary as part of the contact begins to slide [19]. Existing studies commonly quantify the extent of incipient slip using the stick ratio, defined as the ratio of the stick region to the total contact area [20]–[22]. Even when the friction coefficient has been measured and the LS calibrated in advance [17], [23], [24], the LS boundary contains no explicit information about the extent of partial slip within the contact. The distance from a measured wrench to that boundary therefore cannot, in general, serve as a physically meaningful measure of the stick-radius ratio $\beta$, particularly under combined tangential and torsional loading. A framework that links stick–slip states to the transmitted frictional wrench is needed.

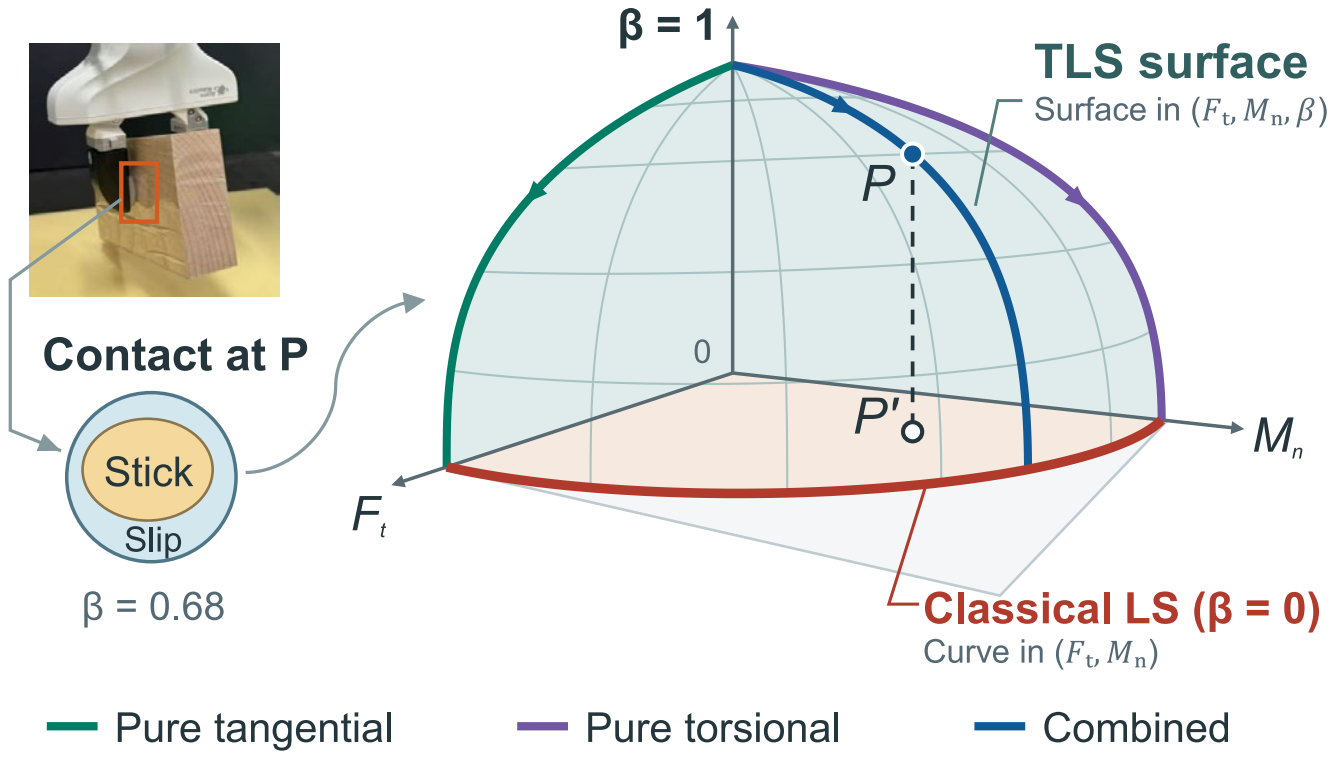

**Fig. 1.** TLS and classical LS in a common coordinate system. The red curve bounds the admissible wrenches in the LS plane and is the $\beta = 0$ section of the TLS. The partial-slip state $P$ lies on the TLS and projects to $P'$ inside the LS.

To address these limitations, this article proposes the transitional limit surface (TLS) for compliant fingertip contacts. As illustrated in Fig. 1, TLS comprises a family of limit surfaces parameterized by the incipient slip degree $\beta$ (the stick-radius ratio under the standard loading process). In Fig. 1, the red classical LS bounds the admissible wrenches in the $(F_t, M_n)$ plane. Adding the stick-radius ratio $\beta$ gives a surface in $(F_t, M_n, \beta)$ whose section at $\beta = 0$ coincides with the classical LS. The partial-slip state $P$ lies on the surface, and its wrench projection $P'$ lies inside the red curve. For Hertzian elastic contact under coupled tangential–torsional loading, a semi-analytical method is developed to compute the theoretical TLS (TTLS), which is then approximated by ellipsoidal and quartic practical TLS (PTLS) models for online use. Simulations and hardware experiments show that TLS can estimate $\beta$ from the measured wrench when the friction and contact parameters are known, or estimate the macro-slip friction limits from the observed $\beta$ and the measured wrench.

The main contributions of this article are summarized as follows:

1) A new concept of transitional limit surface is proposed to link partial-slip states to frictional wrench envelopes indexed by the incipient slip degree.

2) A contact model and semi-analytical method are developed to construct the theoretical TLS for Hertzian elastic contact under coupled tangential–torsional loading, together with approximate computational models for online use.
3) A practical TLS construction and application approach is presented; experiments show that TLS can estimate the incipient slip degree under eccentric loading and predict the macro-slip friction limit at an early stage.

## II. Related Work

### *A. Limit Surface Theory*

Coulomb friction remains the classical contact model and the basis for later friction analyses. Dahl treated friction via microscopic bristle contacts and micro-displacement [25], and Canudas de Wit *et al.* proposed the LuGre model to include Stribeck effects and viscosity [26]–[28]. For planar contact, the frictional wrench is three-dimensional, so friction-cone point models are insufficient when moments arise. Goyal *et al.* proposed limit surfaces [9]: under Coulomb friction and a fixed contact profile, admissible frictional wrenches form a convex set whose boundary is the LS, from which friction limits can be computed when interface properties are known.

For practical use, Howe and Cutkosky approximated the LS by a 3-D ellipsoid [10]. Beyond Hertzian/uniform pressure assumptions, Xydas and Kao used power-law distributions [11], Fakhari *et al.* accounted for tangential-load distortion [29], and convex fourth-order polynomials have improved fitting accuracy [23]. Further extensions address viscoelastic soft fingers [16], soft/non-planar contacts [17], [30]–[32], and dynamic friction via LuGre–LS coupling [18]. Xu *et al.* also derived six-dimensional LS models with ellipsoidal/quartic representations [17].

In summary, the limit surface provides the feasible set of frictional wrenches. Although subsequent studies have mainly focused on modifying LS theory to accommodate more complex contact conditions, they remain limited to analyzing the boundary of macro slip. This article models the incipient slip process to characterize wrench behavior inside the LS.

### *B. Incipient Slip Modeling*

Under tangential force or torque, local slip begins at the contact edge while the center remains stuck—termed incipient slip [33]. Cattaneo first established a mathematical model for analyzing incipient slip in tangential elastic contact [34]. Nowell *et al.* included normal–tangential coupling for cylinder–substrate contact [35]. Besides, the distribution of contact shear forces under pure torsional loading was first presented by Lubkin [36]. Jäger further proposed a superposition method based on the solution of a rigid punch to simplify the computation [37], [38].

No analytical solution is yet available for combined tangential force and torque during incipient slip. Liu and Paul gave a closed form only for fully developed sliding [39]. Related partial-slip and stick/slip problems are commonly studied with finite element models [40]–[43]. Semi-analytical methods are also widely used: by precomputing unit-stress responses they solve contact fields more efficiently than finite element methods. Chen and Wang combined the conjugate gradient method with fast Fourier transforms to study tangential incipient slip [44]; Liu *et al.* and Wang *et al.* analyzed stick-region evolution and coupled tangential–torsional loadings [45]–[47].

In conclusion, existing studies have extensively analyzed stress–strain distributions and stick-region evolution during incipient slip, including uncoupled analytical maps from stick radius to load (Cattaneo–Mindlin / Lubkin / Jäger) and semi-analytical solvers for coupled tangential–torsional contact. What has been missing in the robotics LS literature is a limit-surface-style formulation that packages these relationships as a continuous family of wrench envelopes indexed by a measurable incipient-slip state, for early friction-limit prediction under coupled loading. In this article, we introduce that TLS framing, connect it to classical LS at macro slip, and use the semi-analytical solution to construct practical models.

## III. Problem Statement

*Principal notation:*

| | |
|---|---|
| ***1) Contact properties*** | |
| $E, \nu, G$ | Young's modulus, Poisson's ratio, and shear modulus, $G = E/[2(1+\nu)]$ |
| $\mu$ | Coefficient of friction |
| $t, \gamma$ | Viscoelastic contact-radius parameters |
| $k, \xi_k, \sigma_k, \kappa$ | Hyperelastic scaling parameters |
| $\Gamma(\cdot), B(\cdot,\cdot)$ | Gamma and Beta functions |
| ***2) Geometric parameters*** | |
| $\Omega, \Omega_B, \Omega_S$ | Contact, stick, and slip regions ($\Omega = \Omega_B \cup \Omega_S$) |
| $r_a, r_b$ | Contact radius and equivalent stick radius |
| $\delta_f, \beta$ | Stick-area ratio and incipient slip degree |
| $\varepsilon_b, \varphi_b$ | Translation and rotation angle of the stick region |
| $\boldsymbol{p}_c, r_c, \tilde{r}_c$ | Instantaneous center $\boldsymbol{p}_c = [-\varepsilon_b/\varphi_b, 0]^T$, rotation radius $r_c$, and $\tilde{r}_c = r_c/r_a$ |
| $\boldsymbol{r}(x,y), \boldsymbol{u}(x,y), \boldsymbol{s}(x,y)$ | Position vector, surface displacement, and local slip at $(x,y)$ |
| ***3) Mechanical parameters*** | |
| $f_z(x,y), f_n$ | Normal pressure distribution and peak normal pressure |
| $\boldsymbol{f}(x,y)$ | Tangential traction vector, $[f_x(x,y), f_y(x,y)]^T$ |
| $F_n, F_t, M_n, \boldsymbol{w}_f$ | Normal force, tangential force, torsional moment, and frictional wrench $[F_x, F_y, M_z]^T$ |
| $\eta_{mn}(\cdot), \bar{\eta}_{mn}(\cdot)$ | Cerruti elastic kernel, integrated kernel |
| ***4) Discretization and solver parameters*** | |
| $p_k, N, N_B, N_S, R$ | Mesh element ($k = 1, \ldots, N$); total, stick, and slip element counts; mesh radius $R = r_a^*/(2\Delta^*)$ |
| $\boldsymbol{x}, \boldsymbol{y}$ | Mesh element coordinate arrays in $\mathbb{R}^N$ |
| $\boldsymbol{f}_x^{(n)}, \boldsymbol{f}_y^{(n)}, \boldsymbol{s}_x^{(n)}, \boldsymbol{s}_y^{(n)}$ | Discrete traction and slip arrays at iteration $n$ |
| $\boldsymbol{y}^{(n)}, \gamma^{(n)}$ | APG extrapolated traction array and Nesterov momentum weight at iteration n |
| $\varepsilon_{\mathrm{KKT}}^{(n)}, \varepsilon_w^{(n)}, L_{\mathrm{FFT}}$ | Normalized KKT residual, relative wrench change, and padded-FFT spectral step bound |
| ***5) TLS model parameters*** | |
| $\psi_0, \psi_\beta$ | Classical LS boundary ($\beta = 0$) and TLS envelope at stick-radius ratio $\beta$ |
| $F_{t,max}^0, M_{n,max}^0$ | Pure-force and pure-torque limits at macro slip |
| $F_{t,max}^\beta, M_{n,max}^\beta$ | Pure-force and pure-torque intercepts at stick-radius ratio $\beta$ |
| $g_1(\cdot), g_2(\cdot)$ | Normalized force and torque scaling functions |
| $\boldsymbol{q}, \boldsymbol{q}_0, \boldsymbol{q}_\beta$ | Normalized wrench $(\tilde{F}_t, \tilde{M}_n)$ on $\psi_0$ and $\psi_\beta$ |

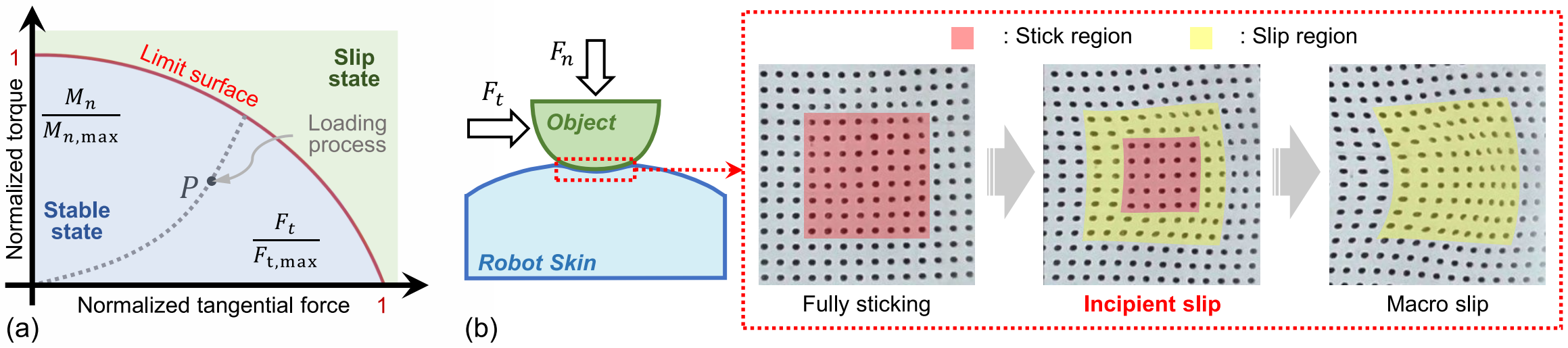

**Fig. 2.** (a) Limit curve in the limit surface theory. LS curve represents the friction limit boundary in the tangential force–torque space. (b) Schematic of the incipient slip process. With the increase of tangential load, the slip region gradually expands from the outside to the inside until the stick region disappears. At this time, the contact surface reaches macro slip.

| | |
|---|---|
| $\omega_i^\beta, \alpha_i^\beta, \varsigma_i^\beta$ | Radial-basis-function transition parameters for TTLS fitting |
| $\chi_3, \chi_4, \tilde{\boldsymbol{x}}_i$ | 3-D/4-D TLS representations and normalized sample $(\tilde{F}_t^\beta, \tilde{M}_n^\beta, \beta)$ |
| $\boldsymbol{A}_e, \boldsymbol{a}_q, \phi_j(\cdot)$ | Ellipsoidal PTLS matrix, quartic PTLS coefficients, and quartic basis |

The classical LS bounds the wrenches that a contact can sustain before macro slip [Fig. 2(a)]. For a given contact profile, the boundary is approximately ellipsoidal in 3-D wrench space and elliptical in the force–torque plane, with parametric form:

$$\psi_0\left(\tilde{F}_t^0, \tilde{M}_n^0\right) = \psi_0\left(\frac{F_t^0}{F_{t,\max}^0}, \frac{M_n^0}{M_{n,\max}^0}\right) = 0, \tag{1}$$

where $\psi_0$ denotes the limit surface; $F_{t,\max}^0$ and $M_{n,\max}^0$ denote the maximum frictional tangential force and torque at macro slip, respectively. The detailed parametric integral expressions in terms of the normalized instantaneous rotation radius $\tilde{r}_c$ are provided in Appendix A [Eqs. (A12)–(A13)].

However, the classical LS does not specify the stick region associated with an interior wrench. During the transition shown in Fig. 2(b), an outer slip region surrounds an inner stick region and expands inward as tangential load or torque increases, until macro slip occurs. Thus, this article considers a two-stage standard loading reference process under normal–tangential decoupling: a constant normal preload $F_n^0 > 0$ is first applied from shear-free contact, followed by quasistatic monotonic proportional stick-region displacement loading along a fixed ray (the resulting reaction force and torque generally do not grow proportionally). During incipient slip within this reference domain, the numerically constructed family of admissible reference wrench envelopes parameterized by $\beta$ retains an LS-like form and is defined as the transitional limit surface. For 3-D wrenches, the TLS family forms a 4-D hypersurface in (wrench, $\beta$); in 2-D force–torque space it appears as a nested family of reference curves, approximated with the same mathematical form as classical LS (validated in Sections V-B and V-C).

Finally, this article derives the TLS model under a given contact profile (geometry, pressure distribution, and early-slip state) with the following assumptions:

1) The grasped object is treated as rigid relative to the soft skin, and the contact is circular with axisymmetric pressure and homogeneous properties. These assumptions are commonly adopted in limit surface studies. For tractability, we adopt Hertzian half-space contact; the numerical comparisons in Section V-C show that variations among the pressure distributions examined have a limited effect on the TLS shape under the specified comparison conditions.

2) The contact profile is assumed measurable online by tactile sensing. Contact geometry varies little during manipulation [17], so only the overall grasp force needs updating and TLS need not be recomputed; normal–tangential coupling in the traction is neglected.

3) This article only considers the quasi-static process before the occurrence of macro slip at the contact interface, while inertial effects after planar sliding are not considered. Therefore, the proposed model does not include velocity or acceleration terms.

# IV. Modeling of Incipient Slip

## *A. Incipient Slip under Uncoupled Loads*

Consider the following soft contact scenario: an external normal force $F_n$, tangential force $F_t$, and torque $M_n$ are applied to a rigid sphere in contact with an elastic body. The interaction induces a stress–strain field distribution within the contact region $\Omega$, which evolves with the incipient slip degree. Let the stick-slip ratio be $\delta_f$, and let the stick radius ratio be $\beta$. In this article, $\beta$ under the standard loading process is adopted to represent the incipient slip degree (i.e., the distance from the macro slip condition). For the simplified cases where the external load consists only of the tangential force $F_t$ or torque $M_n$, analytical solutions can be obtained as follows.

1) Tangential force only:

According to the method proposed by Cattaneo [34], the shear traction distribution can be constructed by superposing Hertzian pressure distributions:

$$f_x = f_x^\Omega - f_x^B, \tag{2}$$

$$f_x^\Omega = f_{t1} \cdot \left[1 - \left(\frac{r}{r_a}\right)^2\right]^{1/2}, r \in [0, r_a], \tag{3}$$

$$f_x^B = f_{t2} \cdot \left[1 - \left(\frac{r}{r_b}\right)^2\right]^{1/2}, r \in [0, r_b]. \tag{4}$$

Based on the potential theory, the tangential displacement field distribution is calculated. Subsequently, $f_{t1}$ and $f_{t2}$ are solved based on the mechanical and geometrical constraints [22]:

$$\begin{cases} f_{t1} = \mu f_n \\ f_{t2} = \mu\beta f_n \end{cases}, \tag{5}$$

where $f_n$ represents the maximum value of the normal pressure distribution. Integrating the shear traction distribution yields the relationship between the tangential force $F_t$ and $\beta$:

$$F_t = \mu F_n(1 - \beta^3), \tag{6}$$

and the tangential displacement within the contact region is:

$$\varepsilon_b = \frac{3(2 - \nu)\mu F_n}{16Gr_a}(1 - \beta^2). \tag{7}$$

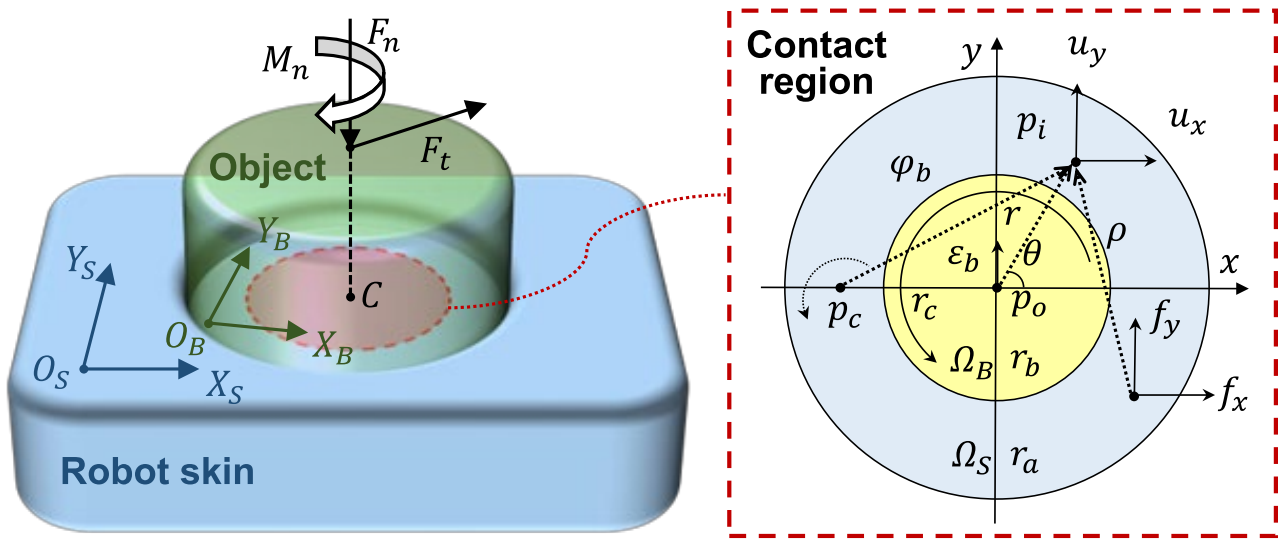

**Fig. 3.** Contact model of incipient slip under coupled loading condition.

When $\beta = 0$ (i.e., macro slip), $F_{t,\max}^0 = \mu F_n$, which satisfies the limit surface condition.

2) Torque only:

Lubkin [36] derived the exact shear traction distribution under pure torsion in terms of complete elliptic integrals. Because that integral form is cumbersome for online use, we adopt the analytical approximation by Jäger [37], which satisfies the boundary conditions and converges to the macro-slip limit at $\beta = 0$. The torque and stick-region rotation angle are expressed as:

$$M_n = \frac{3\pi}{16}\mu F_n r_a(1 - \beta^2)\left[1 + \left(\frac{16}{3\pi} - 1\right)\beta^2\right], \tag{8}$$

$$\varphi_b = -\frac{9\pi}{16^2}\frac{\mu F_n}{G{r_a}^2}\ln\left[\left(2 - \frac{16}{3\pi}\right)\beta^2 + \left(\frac{16}{3\pi} - 1\right)\beta^4\right]. \tag{9}$$

When $\beta = 0$, $M_{n,\max}^0 = 3\pi\mu F_n r_a/16$, which satisfies the limit surface condition.

For these uncoupled loading cases, the boundary between the stick region and the slip region is circular and centered at the contact center. This is because both loading conditions satisfy axisymmetric stress–strain conditions. In contrast, when the tangential force and torque are applied simultaneously, the computational results presented in Section V-A show that the boundary of the stick region becomes significantly more complex, exhibiting shapes such as ellipses and teardrops.

## *B. Incipient Slip under Coupled Loads*

Next, consider the general loading case in which the tangential force and torque are simultaneously applied, as shown in Fig. 3. Let the normal load be $F_n$. The frictional contact is subjected to a tangential force $F_t$ acting along the $y$-direction and a torque $M_n$ about the normal to the contact interface. Two points, $p_i$ and $p_j$, are selected on the contact interface $\Omega_S \cup \Omega_B$, where the displacement $\boldsymbol{u}(x_i, y_i)$ at $p_i$ and the distributed tangential traction $\boldsymbol{f}(x_j, y_j)$ at $p_j$ are considered. When a unit tangential traction acting in the $m$-direction ($m \in \{x, y\}$) is applied at $p_j$, the resulting displacement at $p_i$ in the $n$-direction ($n \in \{x, y\}$) is denoted by $\eta_{mn}(i, j)$. Collecting the directional components into the symmetric 2×2 Cerruti influence kernel $\boldsymbol{H}(i, j)$ [48] (explicit components in Appendix B, Eqs. (B1)–(B4)), the surface tangential displacement at $p_i$ is linearly coupled to the traction distribution over $\Omega$ by:

$$\boldsymbol{u}(x_i, y_i) = \iint_{\Omega} \boldsymbol{H}(i, j)\boldsymbol{f}(x_j, y_j)\mathrm{d}x_j\mathrm{d}y_j, \tag{10}$$

The constraints associated with Eq. (10) are further analyzed. The general characteristics of incipient slip can be summarized as follows: (a) Within the stick region, the mechanical constraint requires that the tangential traction must not exceed the Coulomb friction limit. In addition, the geometric constraint requires that the relative slip at each contact point be zero. (b) Within the slip region, the mechanical constraint requires that the tangential traction reaches the Coulomb friction limit, and its direction must be opposite to that of the relative sliding tendency. Besides, by definition, the slip displacement represents the relative displacement mismatch between the two contacting surfaces.

Since the motion of the stick region can be approximated as a rigid-body rotation about an instantaneous center, analogous to the center of rotation in the limit surface theory, the stick region can be treated as undergoing rigid-body motion. Following the derivation of the limit surface theory, the equivalent center of rotation is defined as:

$$\boldsymbol{p}_c = [r_c \quad 0]^T = [-\varepsilon_b/\varphi_b \quad 0]^T. \tag{11}$$

Note that Eq. (11) defines $r_c$ strictly as a stick-region displacement ratio (pure translation corresponds to $|r_c| \to \infty$ and pure torsion to $r_c = 0$ ). Based on the fundamental characteristics of incipient slip, the constraint conditions can be formulated mathematically as follows.

1) For the stick region:

$$\boldsymbol{u}(x, y) = -(\boldsymbol{r} - \boldsymbol{r}_c) \times \boldsymbol{\varphi}_b, \;\; p \in \Omega_B, \tag{12}$$

$$\|\boldsymbol{f}(x, y)\| < \mu f_z(x, y), \;\; p \in \Omega_B. \tag{13}$$

2) For the slip region:

$$\boldsymbol{u}(x, y) = -(\boldsymbol{r} - \boldsymbol{r}_c) \times \boldsymbol{\varphi}_b + \boldsymbol{s}(x, y), \;\; p \in \Omega_S, \tag{14}$$

$$\boldsymbol{f}(x, y) \cdot \boldsymbol{s}(x, y) < 0,$$

$$\boldsymbol{f}(x, y) = -\mu f_z(x, y)\frac{\boldsymbol{s}(x, y)}{\|\boldsymbol{s}(x, y)\|}, \quad p \in \Omega_S \; (\boldsymbol{s} \neq 0), \tag{15}$$

$$\|\boldsymbol{f}(x, y)\| = \mu f_z(x, y), \;\; p \in \Omega_S, \tag{16}$$

From Eq. (14), the local relative slip $\boldsymbol{s} = \boldsymbol{u} - \boldsymbol{u}_{\mathrm{rigid}}$, where $\boldsymbol{u}_{\mathrm{rigid}} = -(\boldsymbol{r} - \boldsymbol{r}_c) \times \boldsymbol{\varphi}_b = (-\varphi_b y, \varepsilon_b + \varphi_b x)^{\mathrm{T}}$, accounts for both stick-region rigid motion and elastic deformation; Coulomb friction in $\Omega_S$ therefore opposes the actual local relative slip $\boldsymbol{s}$ wherever $f_z > 0$ and $\boldsymbol{s} \neq 0$ (points at incipient yield with $\boldsymbol{s} = 0$ carry boundary traction without sliding, and points with $f_z = 0$ have $\boldsymbol{f} = 0$). Variationally, Eqs. (12)–(16) are the Karush–Kuhn–Tucker (KKT) optimality conditions of minimizing the strictly convex discrete complementary potential energy $\frac{1}{2}\boldsymbol{f}^{\mathrm{T}}\boldsymbol{\Theta}\boldsymbol{f} - \boldsymbol{u}_{\mathrm{rigid}}^{\mathrm{T}}\boldsymbol{f}$ over the product of per-element Coulomb disks $\mathcal{C} = \prod\{\|\boldsymbol{f}_k\| \leq \mu f_{z,k}\}$, guaranteeing a unique traction solution for any prescribed $(\varepsilon_b, \varphi_b)$.

Here, $f_z(x, y)$ denotes the normal pressure distribution. For Hertzian contact, it is given by:

$$f_z(x, y) = f_n \cdot \left[1 - \frac{x^2 + y^2}{(r_a)^2}\right]^{1/2}. \tag{17}$$

Finally, the total frictional wrench is obtained by integrating the tangential traction over the contact region in accordance with force equilibrium:

$$F_x = 0, \tag{18}$$

$$F_y = \iint_{\Omega_S \cup \Omega_B} f_y(x, y)\mathrm{d}x\mathrm{d}y = F_t, \tag{19}$$

$$M_n = \iint_{\Omega_S \cup \Omega_B} \left(\boldsymbol{r} \times \boldsymbol{f}(x, y)\right)_z \mathrm{dxdy} =$$

$$\iint_{\Omega_S \cup \Omega_B} \left[-f_x(x, y)y + f_y(x, y)x\right]\mathrm{dxdy}, \tag{20}$$

### *C. Calculation of Friction Wrench*

Section IV-B derives the formulation for computing the frictional wrench under coupled loading. In this case, the stress–strain distribution over the contact interface becomes considerably more complex. Since the traction distribution no longer satisfies the axisymmetric assumption, it is difficult to derive a closed-form analytical solution. Inspired by the contact-mechanics formulations in [44]–[47], this article minimizes the strictly convex complementary potential energy via an accelerated projected-gradient (APG) method with adaptive restart to obtain the discrete traction field.

Specifically, the contact patch $\Omega$ is discretized into $N$ square elements, and the uniform-grid Cerruti integral in Eq. (10)—including the exact analytical self-influence diagonal term—is evaluated via zero-padded 2-D FFT convolution. For each prescribed stick-region translation and rotation $(\varepsilon_b, \varphi_b)$, the APG solver updates all contact elements simultaneously along the local slip gradient $-\boldsymbol{s}$ using the padded-FFT spectral step bound $1/L_{\mathrm{FFT}}$ and projects each element radially onto its local Coulomb disk $\|\boldsymbol{f}_k\| \leq \mu f_{z,k}$ (with $\boldsymbol{f}_k = 0$ on zero-pressure boundary elements where $f_{z,k} = 0$), allowing slipping tractions to rotate freely into alignment with Eq. (15) or re-enter $\Omega_B$. Iterations terminate only when both the normalized KKT projected-gradient residual and the relative wrench change fall below strict tolerances, with $n_{\max} = 1{,}000$ treated strictly as a non-convergence safeguard. Full discretization and verification are detailed in Appendix B [Eqs. (B5)–(B19)], while equilibrium and uniqueness are proved in Appendix C.

Let $N$ denote the total number of equal-area cells (area $4\Delta^2$) in the rasterized contact disk, partitioned into $N_B$ positive-pressure cells classified in stick, $N_S$ positive-pressure cells at the Coulomb friction bound, and $N_0$ zero-pressure boundary cells. Once converged, the discrete incipient slip degree $\beta_h$ (abbreviated as $\beta$) is computed as:

$$\beta_h = \sqrt{\frac{N_B}{N}}. \tag{21}$$

More generally, for any segmented contact region of area $\mathrm{A} > 0$ containing a stick region of area $\mathrm{A_B}$, defining the area-equivalent radii $r_{\mathrm{B,eq}} = \sqrt{\mathrm{A_B}/\pi}$ and $r_{\mathrm{A,eq}} = \sqrt{\mathrm{A}/\pi}$ yields the area-equivalent stick-radius ratio $\beta_{\mathrm{eq}} = r_{\mathrm{B,eq}}/r_{\mathrm{A,eq}} = \sqrt{\mathrm{A_B}/\mathrm{A}}$. For concentric circular stick regions (pure tangential or pure torsional loading), $\beta_{\mathrm{eq}}$ reduces exactly to $r_b/r_a$. Thus, for non-circular stick regions, $\beta_{\mathrm{eq}}$ provides a scalar area-equivalent surrogate that omits spatial shape and lever-arm effects.

## V. Transitional Limit Surface

### *A. Settings of Calculation*

Section IV presents the numerical method for computing the frictional wrench during incipient slip. Based on a uniformly discretized mesh, the proposed method repeatedly solves for the corresponding frictional wrench $\boldsymbol{q} = (F_t, M_n)$ at different incipient slip degrees by varying $\varepsilon_b$ and $\varphi_b$. Since the considered contact problem exhibits axisymmetric contact characteristics, the contact region is discretized using a circular boundary via the Bresenham circle algorithm [49], which produces more uniform boundary-element spacing than the midpoint circle algorithm. Each element uses uniform square-cell quadrature [Eq. (B7)], while boundary elements where the Hertzian pressure vanishes carry zero traction and are excluded from the active Coulomb constraints. The coordinate system and elastic problem are expressed in consistent dimensionless reference units in Table I, for which Eq. (7) yields the exact dimensionless full-slip scale $\varepsilon_{\max}/r_a = 1.12 \times 10^{-6}$. The ranges $\varepsilon_b \in [0, 1.288 \times 10^{-6}]$ and $\varphi_b \in [0, 2.60 \times 10^{-6}]$ are selected so that $\tilde{F}_t$ and $\tilde{M}_n$ nearly span $[0,1]$. Fig. 4 illustrates two mesh examples. Using a $100 \times 100$ loading grid, 10,000 nonzero contact states are generated, and all states satisfy the dual convergence tolerances in Appendix B.

Fig. 5 presents a representative example of the numerical results. As the iterations proceed, the slip region gradually propagates from the outer boundary toward the interior until the computed frictional wrench converges. Under pure tangential-force or pure torque loading, the stick region is a centrosymmetric circle. When tangential force and torque are both applied, the stick region is no longer a concentric circle: by mirror symmetry about the $x$-axis (perpendicular to $F_t$), it shifts off-center along the $-x$-axis toward the instantaneous center of rotation and elongates into an off-center ellipse (e.g., centroid at $\mathrm{x} \approx -0.48r_a$ and $\beta_h = 0.2604$ in Fig. 5). As tangential–torsional coupling strengthens, both the off-center shift and non-circularity increase relative to the pure-loading circular limits. Consequently, $F_{\mathrm{t,max}}^{\beta}$ and $M_{\mathrm{n,max}}^{\beta}$ correspond to the two limiting loading cases of pure tangential-force loading and pure torque loading, respectively.

TABLE I
DIMENSIONLESS REFERENCE GRID DISCRETIZATION PARAMETERS

| Elastic modulus E* | Poisson's ratio ν | Coefficient of friction μ | Normal force $F_n$* | Contact radius $r_a$* | Grid size 2Δ* |
| --- | --- | --- | --- | --- | --- |
| $3 \times 10^5$ | 0.4 | 0.4 | 1 | 1 | 0.025 |

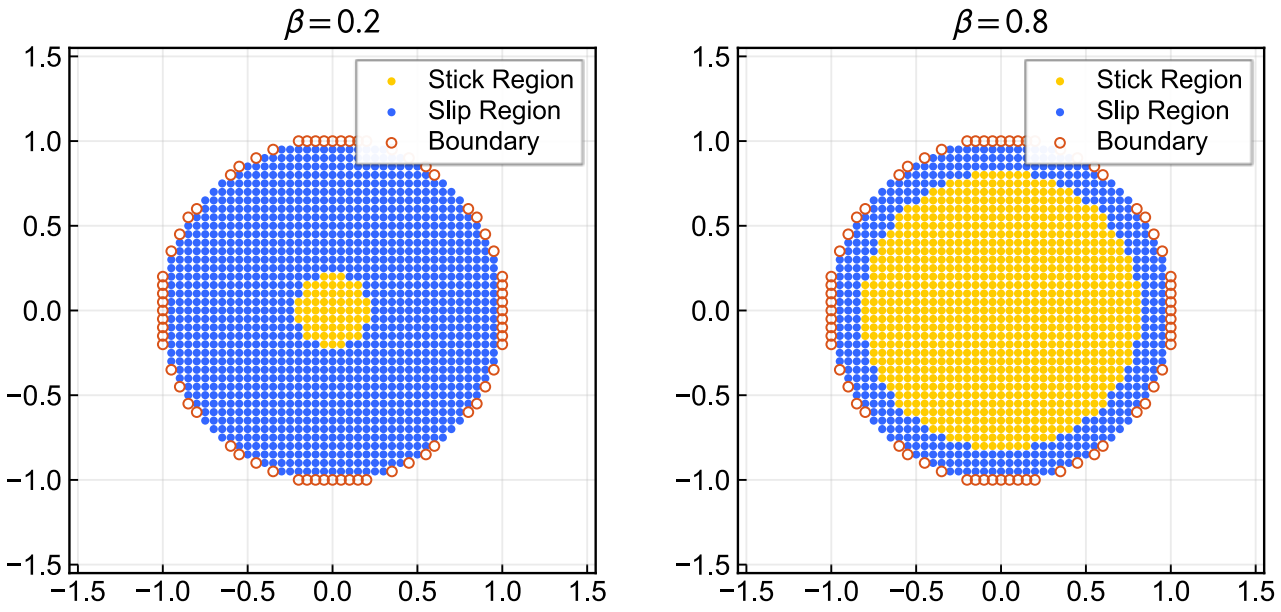

**Fig. 4.** Grid discretization results. Geometric Bresenham examples ($r_a = 1$, $2\Delta = 0.05$, $N = 1{,}313$) with $r_b/r_a$ =0.2 and 0.8.

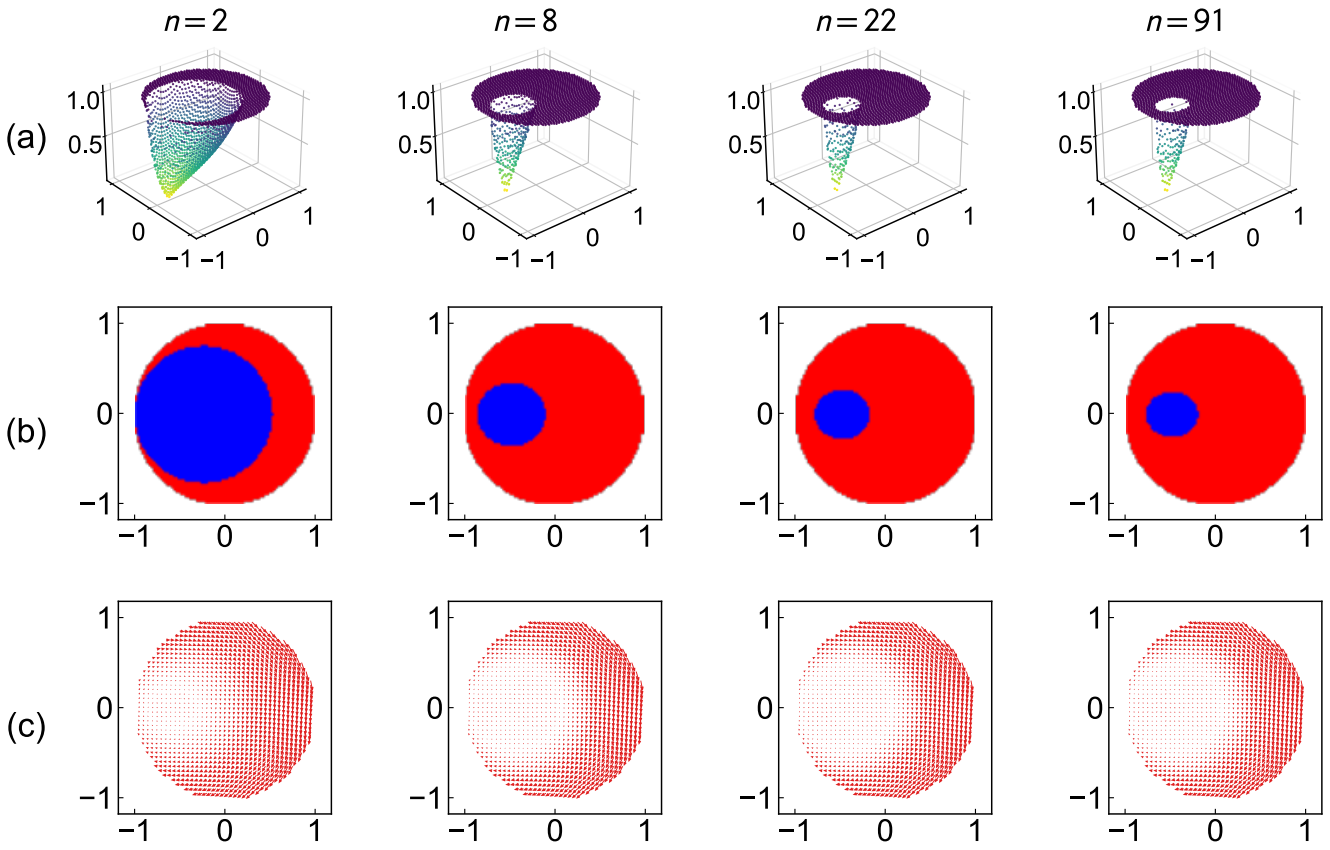

**Fig. 5.** Numerical computation results with $\varepsilon_b = 1 \times 10^{-6}$ and $\varphi_b = 1.2 \times 10^{-6}$ across APG iterations (2, 8, 22, and 91). (a) Distribution of the local contact factor [$c_f = \|\boldsymbol{f}_k\|/(\mu f_{z,k})$ on $f_{z,k} > 0$]. (b) Partition of the stick (blue) and slip (red) regions. (c) Local slip field plotted with a common arrow scale across snapshots.

## *B. Theoretical TLS*

Based on the setup described in Section V-A, the normalized frictional wrench can be computed as:

$$\tilde{\boldsymbol{q}} = (\tilde{F}_t, \tilde{M}_n) = (F_t/F_{t,\max}^0, M_n/M_{n,\max}^0), \tag{22}$$

where $F_{\mathrm{t,max}}^0$ and $M_{\mathrm{n,max}}^0$ were determined in Section IV-A as $F_{\mathrm{t,max}}^0 = \mu F_n$ and $M_{\mathrm{n,max}}^0 = 3\pi\mu F_n r_a/16$, respectively. A series of target values of $\beta$ are then selected, and the computed samples within the absolute slice window $|\Delta\beta| < 0.012$ are grouped together to approximately represent the set of $\tilde{\boldsymbol{q}}^\beta = (\tilde{F}_t^\beta, \tilde{M}_n^\beta)$ corresponding to the same $\beta$.

Furthermore, the following scaling functions are defined:

$$g_1(\beta) = 1 - \beta^3, \tag{23}$$

$$g_2(\beta) = (1 - \beta^2)\left[1 + \left(\frac{16}{3\pi} - 1\right)\beta^2\right]. \tag{24}$$

The scaling functions $g_1(\beta)$ and $g_2(\beta)$ describe the reduction in the maximum frictional wrench under pure tangential-force loading and pure torque loading, respectively, as the incipient slip degree increases. Both scaling functions are negatively correlated with $\beta$ and approach zero as $\beta$ approaches 1, which satisfy $g_1(\beta) = F_{t,\max}^\beta/F_{t,\max}^0$, $g_2(\beta) = M_{n,\max}^\beta/M_{n,\max}^0$.

First, this subsection evaluates the consistency between the numerical results and the analytical models for pure tangential-force, pure torsional, and macro-slip loading. As shown in Fig. 6(a) and (b), main-grid states within a 1% near-axis band ($\tilde{M}_n \le 0.01$ or $\tilde{F}_t \le 0.01$) are compared against Eqs. (23) and (24), while Fig. 6(c) compares a dedicated 35-state large-load macro-slip sweep ($\beta \le 0.014$) against the classical LS. Table II summarizes the 1%-band discrepancies. These results confirm close agreement with the analytical benchmarks without empirical rescaling.

Furthermore, the numerical results are compared with the scaling relations in Eqs. (23)–(25). Specifically, for each prescribed $\beta$, states within the absolute slice window $|\Delta\beta| < 0.012$ are grouped and normalized by $g_1(\beta)$ and $g_2(\beta)$, as illustrated in Fig. 7(a). For large $\beta$ (far from macro slip), the scaled wrenches follow the linear stiffness trend of fully sticking contact [50], whereas nonlinearity grows as the stick region shrinks. Using the magnitude of the normalized instantaneous rotation radius $|\tilde{r}_c| = |r_c|/r_a = |\varepsilon_b|/(r_a|\varphi_b|)$ [cf. Eq. (11)], Fig. 7(b) plots the scaled distributions $\tilde{F}_t/g_1(\beta)$ and $\tilde{M}_n/g_2(\beta)$ at $F_n = 1$. Consistent with macro-slip findings in [39], the curves across different $\beta$ levels collapse onto a common S-shaped force profile and Gaussian torque profile, confirming that the partial-slip envelope retains the functional structure of the classical LS after scaling by $g_1(\beta)$ and $g_2(\beta)$.

Based on the above analyses and validations, for a given incipient slip degree, the relationship between the tangential friction force and the torque exhibits a distribution similar to that predicted by the LS theory. Motivated by this observation, this article extends the limit surface concept and introduces the theoretical transitional limit surface (TTLS). Specifically, at a prescribed stick-radius ratio $\beta$ (defining the reference envelope for maintaining at least a stick-radius ratio $\beta$), the reference boundary of the tangential friction force and torque is described by the trajectory $\psi_\beta$, which satisfies:

$$\psi_\beta\left(\frac{\tilde{F}_t^\beta}{g_1(\beta)}, \frac{\tilde{M}_n^\beta}{g_2(\beta)}\right) = \psi_\beta\left(\frac{F_t^\beta}{g_1(\beta) \cdot F_{t,\max}^0}, \frac{M_n^\beta}{g_2(\beta) \cdot M_{n,\max}^0}\right) = 0. \tag{25}$$

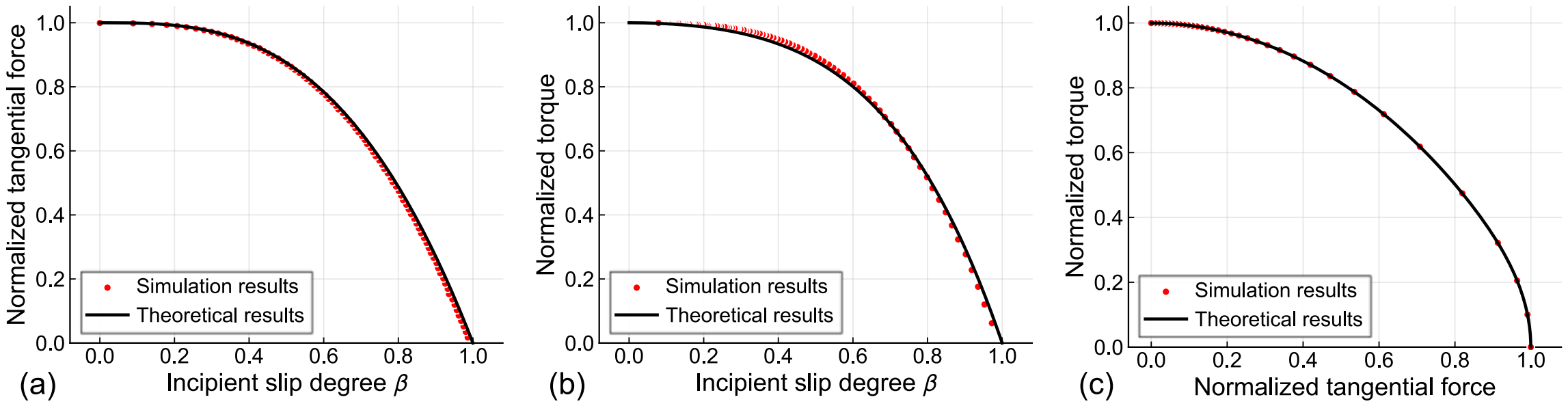

**Fig. 6.** Comparison between the numerical results and theoretical models. (a) Near-pure tangential states ($\tilde{M}_n \leq 0.01$). (b) Near-pure torsional states ($\tilde{F}_t \leq 0.01$). (c) Macro-slip envelope from a 35-state large-load sweep ($\beta \leq 0.014$).

TABLE II
COMPARISON OF THEORETICAL AND NUMERICAL RESULTS

| | Root mean square error (RMSE) | Mean absolute error (MAE) | Maximum absolute error (MaxAE) |
|---|---|---|---|
| $\tilde{F}_t$ | 0.0118 | 0.0090 | 0.0279 |
| $\tilde{M}_n$ | 0.0098 | 0.0081 | 0.0306 |

By analogy with the LS theory, radial basis functions are also employed to fit $\psi_\beta$:

$$\tilde{F}_t^{\beta}(\tilde{r}_c) = g_1(\beta) \sum_{i=1}^{n} \omega_{f_i}^{\beta} \left( \frac{2}{1 + e^{\alpha_{f_i}^{\beta}\left(\tilde{r}_c - \varsigma_{f_i}^{\beta}\right)}} - 1 \right). \tag{26}$$

$$\tilde{M}_n^{\beta}(\tilde{r}_c) = g_2(\beta) \sum_{i=1}^{n} \omega_{m_i}^{\beta} e^{-\frac{\left(\tilde{r}_c - \varsigma_{m_i}^{\beta}\right)^2}{2\left(\alpha_{m_i}^{\beta}\right)^2}}. \tag{27}$$

where $\omega_{f_i}^{\beta}$, $\omega_{m_i}^{\beta}$, $\alpha_{f_i}^{\beta}$, $\alpha_{m_i}^{\beta}$, $\varsigma_{f_i}^{\beta}$, and $\varsigma_{m_i}^{\beta}$ are transitional parameters. As $\beta$ approaches zero, $\psi_\beta$ converges to $\psi_0$:

$$\psi_{\beta=0} \left( \frac{\tilde{F}_t^{\beta}}{g_1(\beta)}, \frac{\tilde{M}_n^{\beta}}{g_2(\beta)} \right) = \psi_0\left(\tilde{F}_t^0, \tilde{M}_n^0\right) = 0. \tag{28}$$

Therefore, the transitional limit surface theory is consistent with the classical limit surface theory.

### *C. Properties of TTLS*

The discussion in Section V-B demonstrates that the TLS theory is compatible with the LS theory: the classical LS is recovered as the special case $\beta = 0$. Similar to the LS, each constant-$\beta$ cross section of the TLS forms a reference boundary curve in the $\tilde{F}_t - \tilde{M}_n$ plane. Fig. 8(a) shows the ordered TLS boundary curves for $\beta \in \{0,0.2,0.4,0.6,0.8\}$ obtained by least-squares polar degree-4 polynomial fitting to the constant-$\beta$ numerical slices ($|\Delta\beta| < 0.012$). As $\beta$ decreases, the fitted wrench boundary expands outward toward the classical LS while the expansion rate decreases. Fig. 8(b) compares the numerical data points against the least-squares fitted curves at $\beta = 0.2, 0.4, 0.6,$ and $0.8$ (radial fitting RMSE 0.0009, 0.0025, 0.0069, and 0.0139, respectively). As $\beta \rightarrow 1$, discretization scatter increases because fewer contact cells slip, whereas medium-to-low stick–slip ratios exhibit tight agreement and cover the primary incipient-slip regime.

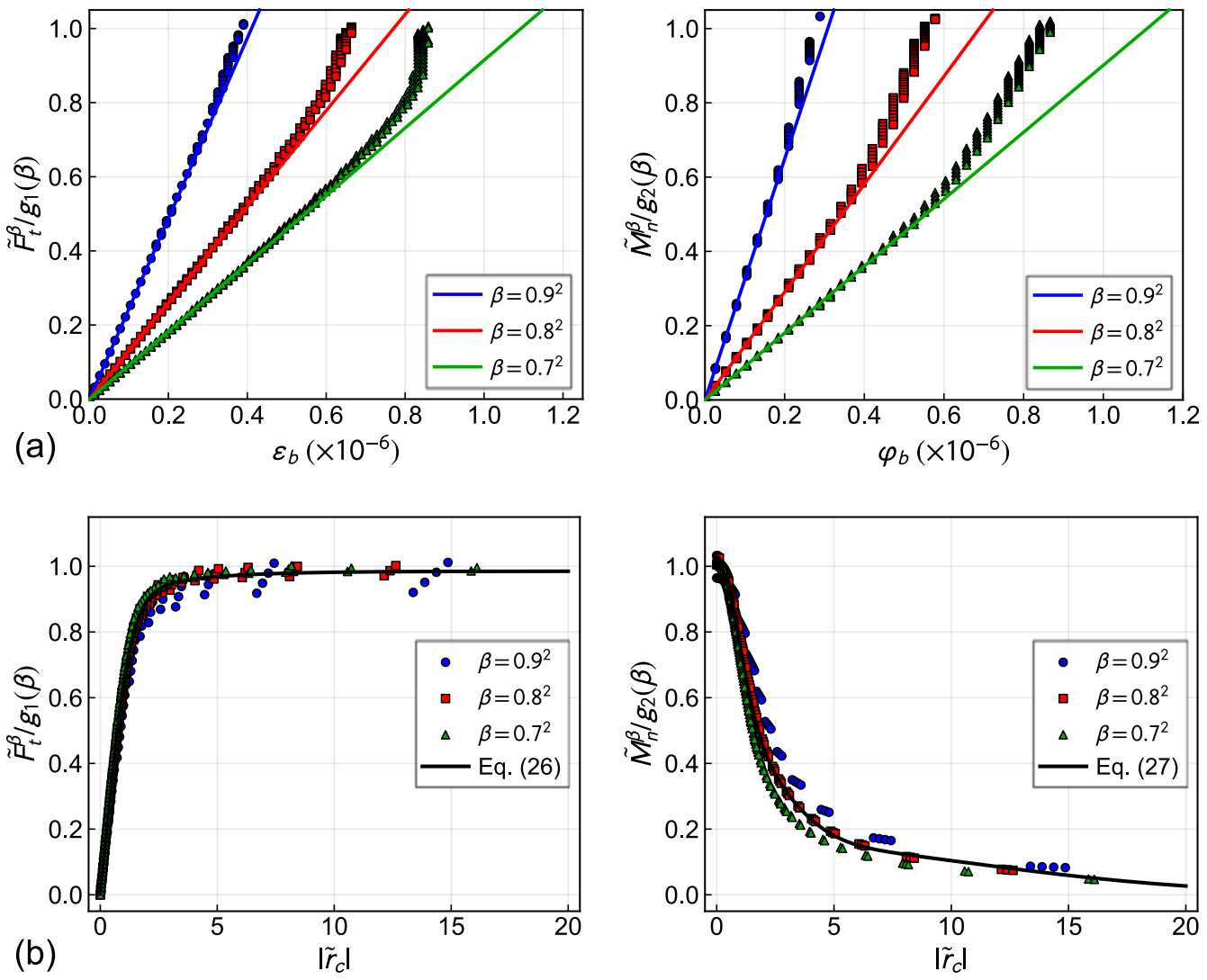

**Fig. 7.** Comparison of scaled friction wrench distributions under different incipient slip degrees (scatter points: simulation results). (a) Scaled $\tilde{F}_t^{\beta}/g_1(\beta)$ and $\tilde{M}_n^{\beta}/g_2(\beta)$ versus $\varepsilon_b$ and $\varphi_b$ with empirical low-load linear stiffness guides. (b) Scaled wrenches versus $|\tilde{r}_c| = |r_c|/r_a$ with curves fitted via Eqs. (26) and (27).

Therefore, the TLS model is approximated by a functional form similar to that of the classical LS. To reduce the computational cost, a unified set of transitional parameters is adopted to fit all TLS curves. Consequently, using the normalized frictional force $\tilde{F}_t$, normalized frictional torque $\tilde{M}_n$, and the incipient slip degree $\beta$ as the coordinate axes, the TLS for planar contact can be represented as a three-dimensional model, denoted by $\chi_3$, as shown in Fig. 9(a). The original data are relatively sparse in some regions since these states cannot be sampled with sufficient resolution under the prescribed discretization of $\varepsilon_b$ and $\varphi_b$ (since pure-torsion full slip requires $\varphi_b \rightarrow \infty$ at the rotation center, the finite $\varphi_b$ sweep reaches $\tilde{M}_n = 0.9993$ at $\beta \approx 0.085$). If the direction of the tangential force is also considered, $\chi_3$ becomes a 3-D projection of the 4-D TLS model $\chi_4$ onto the tangential-force direction. Compared with the classical LS model, the 4-D TLS model $\chi_4$ introduces an additional dimension corresponding to the incipient slip degree. In fact, the projection of $\chi_4$ at $\beta = 0$ is exactly the frictional wrench surface represented by the classical LS.

Furthermore, Fig. 10 analyzes the influence of different normal pressure distributions on the construction of the TLS. According to [11], two representative cases (uniform pressure and a hyperelastic profile with $\mathrm{k} = 4$) are compared against the Hertzian contact condition. To isolate the effect of the pressure distribution, all configurations share the same contact radius, total normal force, and uniform coefficient of friction, while using each profile’s own continuum torque limit $M_{n,max}^{0}$ (see Table I in [10]). The result confirms that each profile is accurately captured by the same positive-definite ellipsoidal form (RMSE 0.020 for uniform, 0.034 for Hertzian, and 0.024 for $\mathrm{k} = 4$). While the overall normalized surface shape remains close across profiles, the fitted coupling cross terms vary with the pressure distribution. Consequently, a common ellipsoidal form applies across the axisymmetric pressure profiles examined, and the Hertzian parameters serve as a close approximation for Hertz-like contacts whereas strongly non-Hertzian profiles should adopt their fitted parameters.

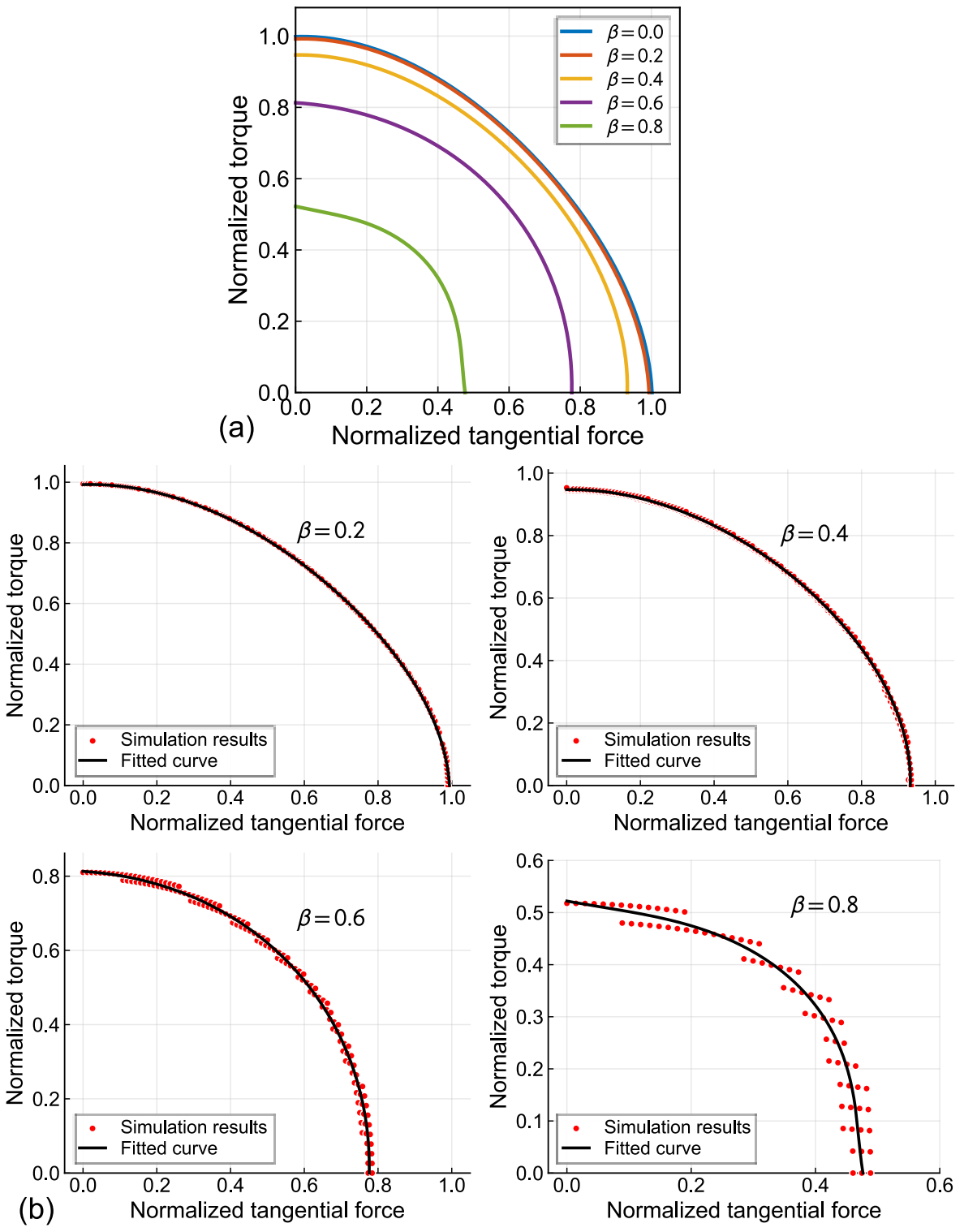

**Fig. 8.** Characteristics of the theoretical transitional limit surface. (a) Schematic illustration of the two-dimensional projections of the TTLS. (b) Transitional limit surface curves under different $\beta$ values.

## *D. Material and Geometric Modification*

The following discusses possible corrections when the material properties, contact geometry, or modeling assumptions deviate from those considered in this model.

1) Material properties:

When hyperelasticity and viscoelasticity of the material are taken into account, both the relationship between the contact radius and the normal force and the normal pressure distribution should be modified accordingly. Since no closed-form analytical solution is available, the approximation derived from the LS model is adopted. Specifically, the maximum frictional torque in Eq. (25) is corrected as

$$M_{n,\max}^{0} = \mu\kappa {F_n}^{\gamma+1}, \tag{29}$$

The definitions of all symbols are given in Appendix A. Furthermore, since the shape of $\psi_\beta$ is altered, it should be re-identified using Eqs. (26) and (27).

2) Contact geometry:

Although this article focuses on planar frictional contact, the concept of the TLS is not restricted to 3-D frictional wrenches. For soft contact in a 6-D workspace, the LS can be extended to the 6-D case following the approach in [17]. Accordingly, the TLS model is represented as a 7-D hypersurface or, equivalently, as a family of 6-D TLSs parameterized by the incipient slip degree. Each 6-D transitional limit surface describes the admissible boundary of the 6-D friction forces and moments at a given incipient slip degree. The construction procedure is as follows. First, the frictional wrench corresponding to a given non-planar contact geometry is computed according to [17], from which the 6-D limit surface is constructed. Conceptually, one can scale the 6-D LS components analogously to $g_1(\beta)$ and $g_2(\beta)$ in Eq. (25).

3) Equivalent incipient slip degree:

In the above formulation, loading follows the two-stage normal-then-mixed proportional-displacement reference process defined in Section III (constant normal preload followed by monotonic stick-region translation and twist). In practical scenarios, however, the normal force, tangential force, and torque generally vary simultaneously. According to [48], when the normal and tangential loading processes are coupled, the same incipient slip degree $\beta$ may correspond to different stress and strain distributions. Although the proposed TLS framework is subject to this limitation in its range of applicability, external disturbances during practical grasping may also violate the assumption of the standard loading process. To address this issue, a traction-matching equivalent state $\beta^*$ can be formulated to map a measured stick-region traction distribution onto an equivalent standard-loading state.

According to the derivation in Section IV-A, for the case of pure tangential-force loading, the tangential traction within the stick region is given by:

$$f_t = \mu f_n \cdot \left\{ \left[ 1 - \left( \frac{r}{r_a} \right)^2 \right]^{1/2} - \left[ \beta^2 - \left( \frac{r}{r_a} \right)^2 \right]^{1/2} \right\}. \tag{30}$$

When the actual tangential traction distribution does not satisfy the standard loading process, the local friction coefficients and the stick/slip regions are first determined using a certain incipient slip measurement method [19]. Then the equivalent standard loading state whose tangential traction distribution matches that within the actual stick region is calculated, and the equivalent stick-slip ratio is converted into the stick radius under the standard loading condition:

$$\frac{\sum_{\Omega_S} f_t^s}{\sum_{\Omega_S} f_n^s} f_n \sum_{\Omega_B} \left\{ \begin{array}{c} \left[ 1 - \left( \frac{r}{r_a} \right)^2 \right]^{1/2} - \\ \max \left( 0, \left[ (\beta^*)^2 - \left( \frac{r}{r_a} \right)^2 \right]^{1/2} \right) \end{array} \right\} = \sum_{\Omega_B} f_t^B. \tag{31}$$

Finally, the corrected $\beta^*$ can be obtained by numerically solving Eq. (31).

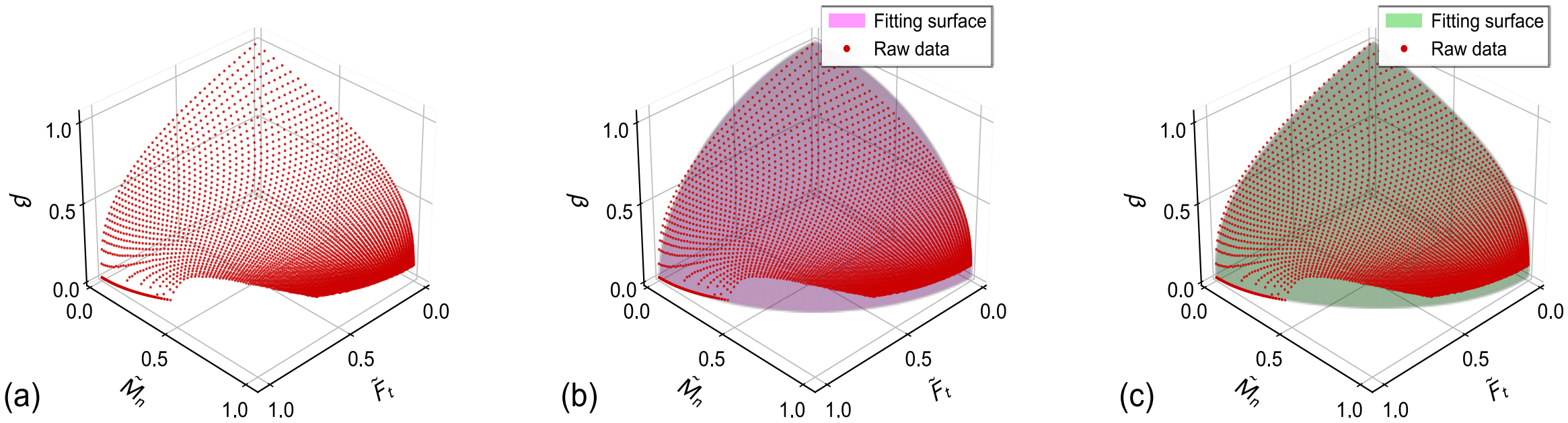

**Fig. 9.** Fitting of the practical transitional limit surface. (a) Numerical results from discrete sampling of the transitional limit surface. (b) PTLS fitted by an ellipsoidal model. (c) PTLS fitted by a quartic surface model.

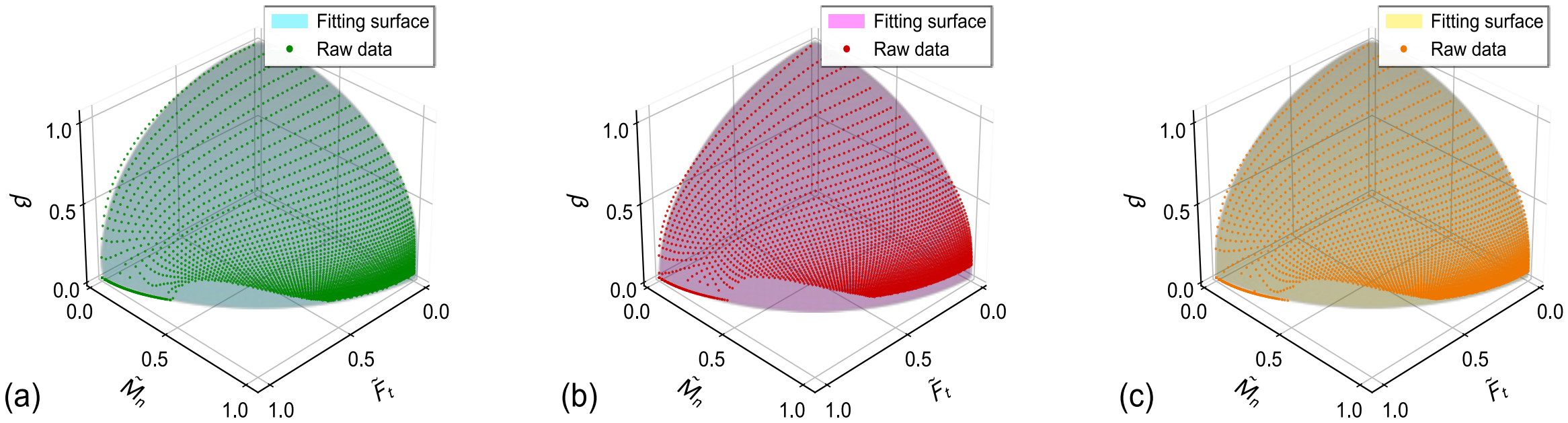

**Fig. 10.** PTLS fitting results under different normal pressure distributions. (a) Uniform pressure distribution. (b) Hertz pressure distribution. (c) Pressure distribution with $k = 4$.

### *E. Building the Practical TLS*

The above discussion has presented the formulation and properties of the TTLS. However, online solving of the transitional parameters in the radial basis functions is generally challenging. Measurement errors, irregular contact surfaces, and other factors may also cause the distribution of the frictional wrench to deviate from the ideal TLS functional relationship. Therefore, this article proposes the ***practical transitional limit surface (PTLS)***, which replaces the analytical radial basis function representation with a fitting-based approach to simplify computation.

A direct approach for constructing the PTLS is to densely sample the contact state space and calculate the frictional wrench corresponding to each state. To improve the efficiency, we assume that the conditions described in Section V-A are always satisfied during the contact process and sample only a finite set of external loading conditions, and the 3-D projection of the PTLS is then constructed. Let $\tilde{x}_i, i \in \{1, \dots, N\}$, denote the $i$-th sampling point, which is defined as $\tilde{x}_i = (\tilde{F}_t^{\beta}, \tilde{M}_n^{\beta}, \beta)$. All three components are normalized, with values ranging from 0 to 1.

The first commonly used fitting model is a three-dimensional ellipsoidal surface, as shown in Fig. 9(b). This model has a geometric center located at the origin and satisfies the following expression:

$$\chi_3(\tilde{\boldsymbol{x}}_i) = \tilde{\boldsymbol{x}}_i^{\mathrm{T}} \boldsymbol{A}_e \tilde{\boldsymbol{x}}_i, \tag{32}$$

where $\boldsymbol{A}_e \in \mathbb{R}^{3 \times 3}$ is a symmetric positive definite matrix. We fix the unit intercepts $A_{11} = A_{22} = A_{33} = 1$ and identify the remaining coupling parameters $\boldsymbol{a}_e = [2A_{12}, 2A_{13}, 2A_{23}]^{\mathrm{T}}$. Writing $\tilde{\boldsymbol{x}}_i = \left[\tilde{x}_{i,1}, \tilde{x}_{i,2}, \tilde{x}_{i,3}\right]^{\mathrm{T}}$, we obtain $\chi_3(\tilde{\boldsymbol{x}}_i) = \| \tilde{\boldsymbol{x}}_i \|_2^2 + \boldsymbol{\phi}_e^{\mathrm{T}}(\tilde{\boldsymbol{x}}_i)\boldsymbol{a}_e$ with $\boldsymbol{\phi}_e(\tilde{\boldsymbol{x}}_i) = \left[\tilde{x}_{i,1}\tilde{x}_{i,2}, \tilde{x}_{i,1}\tilde{x}_{i,3}, \tilde{x}_{i,2}\tilde{x}_{i,3}\right]^{\mathrm{T}}$. Stacking all $N$ samples into $\boldsymbol{\Phi}_e \in \mathbb{R}^{\mathrm{N} \times 3}$ and target vector $\boldsymbol{y}_e \in \mathbb{R}^{\mathrm{N}}$ with entries $y_{e,i} = 1 - \|\tilde{\boldsymbol{x}}_i\|^2$, the ordinary least-squares problem and its closed-form solution are:

$$\min_{\boldsymbol{a}_e \in \mathbb{R}^3} \frac{1}{2} \|\boldsymbol{\Phi}_e \boldsymbol{a}_e - \boldsymbol{y}_e\|_2^2, \;\; \boldsymbol{a}_e = (\boldsymbol{\Phi}_e^{\mathrm{T}} \boldsymbol{\Phi}_e)^{-1} \boldsymbol{\Phi}_e^{\mathrm{T}} \boldsymbol{y}_e. \tag{33}$$

Numerically, $\boldsymbol{\Phi}_e \boldsymbol{a}_e \approx \boldsymbol{y}_e$ is solved via thin QR factorization, yielding $\boldsymbol{a}_e = [0.1283, 0.0574, -0.1003]^{\mathrm{T}}$. Setting unit intercepts guarantees a unique positive radial (inverse-friction) scale for any nonzero wrench direction at any fixed $\beta \in [0,1)$; when inverting $\beta$ from a measured wrench, the physical root in $[0,1]$ is selected.

Existing studies have also employed fourth-order polynomial models to fit the profiles of LSs [13], [17]. Accordingly, a homogeneous degree-4 quartic surface [Fig. 9(c)] is adopted as the second representation for the envelope of the sampled data. Its compact expression is $\chi_3(\tilde{\boldsymbol{x}}_i) = \boldsymbol{\phi}_q(\tilde{\boldsymbol{x}}_i)^{\mathrm{T}} \boldsymbol{a}_q = 1$, where $\boldsymbol{\phi}_q(\tilde{\boldsymbol{x}}_i) \in \mathbb{R}^{15}$ collects the 15 unique homogeneous degree-4 monomials (explicit formulation in Appendix D). Using the parameter settings in Section V-A, both models are compared via the point-wise surface residual $|\chi_3(\tilde{\boldsymbol{x}}_i) - 1|$ across the $N$ sampled states. Across the 10,000 converged Hertzian states, the 3-parameter ellipsoidal PTLS achieves an RMSE of 0.034 and a MaxAE of 0.148, whereas the 15-term quartic PTLS reaches an RMSE of 0.007 and a MaxAE of 0.048 ($\mathrm{cond}(\boldsymbol{\Phi}_q) = 174.3$). Because the quartic surface closely reproduces the steep non-ellipsoidal shoulder of the Hertzian TLS [cf. Eqs. (23)–(24)], we adopt it as the default model in Sections VI and VII-C. By contrast, the strictly positive-definite 3-parameter ellipsoid admits fast closed-form inversion and naturally regularizes noisy high-$\beta$ tactile readings near $\beta \to 1$; both models are directly compared under unknown-friction early slip in Section VII-E.

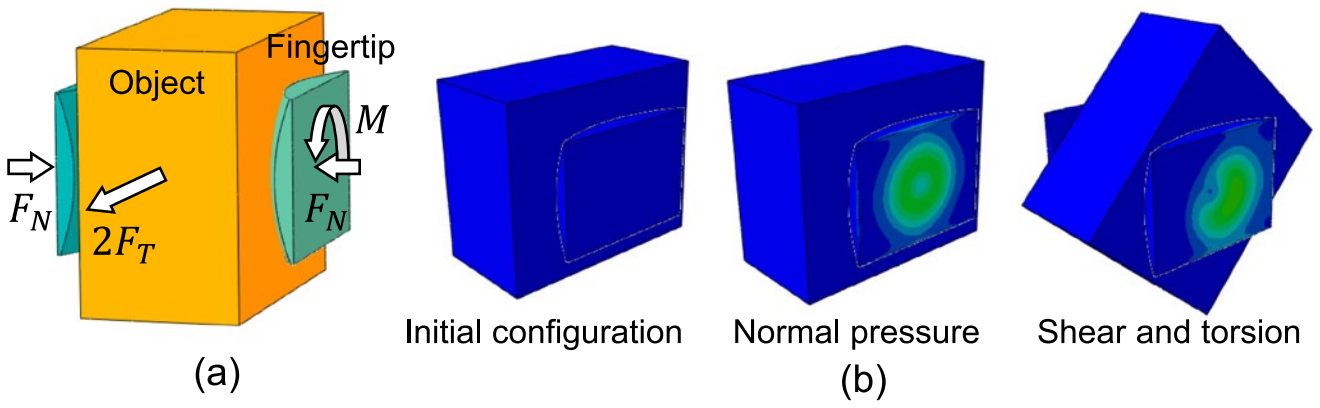

**Fig. 11.** Simulation model and contact process. (a) Simulation model. (b) Contact process.

The resulting PTLS relates frictional wrench to the equivalent early-slip degree and enables two applications:

1) Predicting the macro-slip friction limits.

With the normalized TLS shape and contact geometry specified, the robot measures $F_n$, $F_t^{\beta}$, $M_n^{\beta}$, and $\beta$ with a tactile sensor. The observed stick-radius ratio identifies the wrench envelope occupied by the contact. By selecting the TTLS model described by Eq. (25), the relationship between the transitional parameters and material properties can be obtained as follows:

$$\mathcal{L}\left(\left\{\omega_{f_i}^{\beta}, \omega_{m_i}^{\beta}, \alpha_{f_i}^{\beta}, \alpha_{m_i}^{\beta}, \varsigma_{f_i}^{\beta}, \varsigma_{m_i}^{\beta}\right\}, \mu, \kappa, \gamma\right) = 0. \tag{34}$$

In the general PTLS formulation, the contact parameters $\{\mu, \kappa, \gamma\}$ need to be identified. Through online measurements, a series of samples $\left(F_n, F_t^{\beta}, M_n^{\beta}, \beta\right)$ can be obtained as discrete observations. Each sample establishes a constraint equation $L_j$. Finally, the contact surface frictional properties can be determined by jointly solving the equation system $\{L_j\}$.

2) Estimating the current stick-radius ratio.

Given the friction coefficient, normal load, and contact geometry, we normalize the measured tangential force and torsional moment by their respective macro-slip limits. We then solve the PTLS (by default the quartic PTLS) for $\beta$. This estimates how much of the contact remains stuck (Section VII-C). A prescribed lower bound on $\beta$ could also define a safety margin for future closed-loop control through the wrench envelope below.

$$\psi_{\beta}\left(\frac{\tilde{F}_t^{\beta}}{g_1(\beta)}, \frac{\tilde{M}_n^{\beta}}{g_2(\beta)}\right) = 0. \tag{35}$$

The target frictional wrench condition can be formulated as:

$$\begin{cases} F_{\text{target}} = (\mu F_n) \cdot \tilde{F}_t^{\beta} \\ M_{\text{target}} = \left(\mu \kappa {F_n}^{\gamma+1}\right) \cdot \tilde{M}_n^{\beta} \end{cases}. \tag{36}$$

## VI. SIMULATION ANALYSIS

### *A. Simulation Model*

In this subsection, the TLS theory is validated using finite element simulations in Abaqus. We model parallel soft fingertips as a cylinder of radius 15 mm and thickness 5 mm with $E$=1 MPa and $\nu$=0.48 [see Fig. 11(a)], according to the geometry and parameters specified in [51]. The contact object can be replaced with different shapes and softness. Sections VI-B1 and B2 use a rigid cuboid (40×40×20 $mm^3$), and Section VI-B3 varies geometry and stiffness. The applied loads include the normal force $F_N$, tangential force $F_T$, and torque $M$, as shown in Fig. 11(a). During the interaction, penalty friction, geometric nonlinearity, finite sliding, and refined near-contact meshes are adopted to avoid simulation errors and numerical divergence.

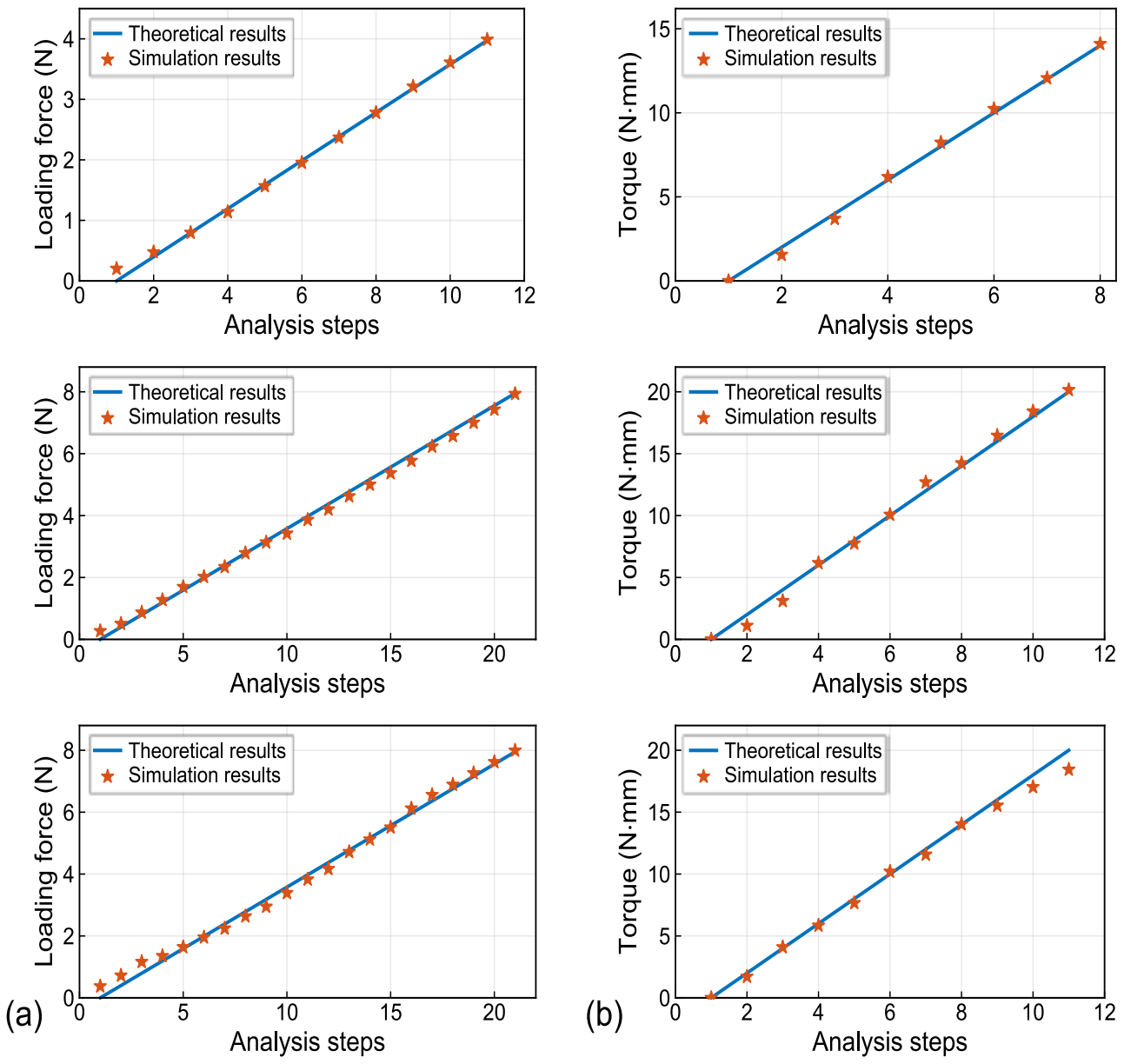

**Fig. 12.** Comparison between the analytical TLS predictions and the simulation results. (a) Pure tangential force. (b) Pure torque. The horizontal axis counts the successive quasi-static loading steps from the onset of the applied tangential force or torque.

### *B. Simulation Validation*

1) Cases with only tangential force or torque.

For pure tangential-force or pure-torque loading on a rigid cuboid, we use the analytical pure-loading relations in Section IV-A and obtain $\beta$ from the local contact factor [52]:

$$c_f = f_t / \mu f_n, \tag{37}$$

where $f_t$ and $f_n$ represent the micro-element tangential force and normal force at the corresponding location, respectively. Theoretically, when the contact factor $c_f$ is less than 1, the local element remains in a stick state under the Coulomb friction constraint; otherwise, local slip occurs. Therefore, the local slip state of all discrete elements can be determined using Eq. (37).

The relationship between $\beta$ and the external load ($F_T$ or $M$) is constructed according to Eqs. (6) and (8), respectively. It has been previously demonstrated that the TLS converges to the analytical solutions under pure tangential force or pure torque conditions. Three pure tangential force conditions and three pure torque conditions are selected in this work. The analytical TLS predictions are compared with the ground-truth values obtained from simulations, as shown in Fig. 12. The analysis step index denotes the successive quasi-static loading steps beginning when the tangential force or torque is first applied. Thus, agreement remains good across varied conditions. Also, the theoretical error first decreases and then increases with increasing load. When the load is small, the measured values are close to the noise level, resulting in relatively large errors. When it becomes large, nonlinear effects become significant and exceed the linear-elastic range.

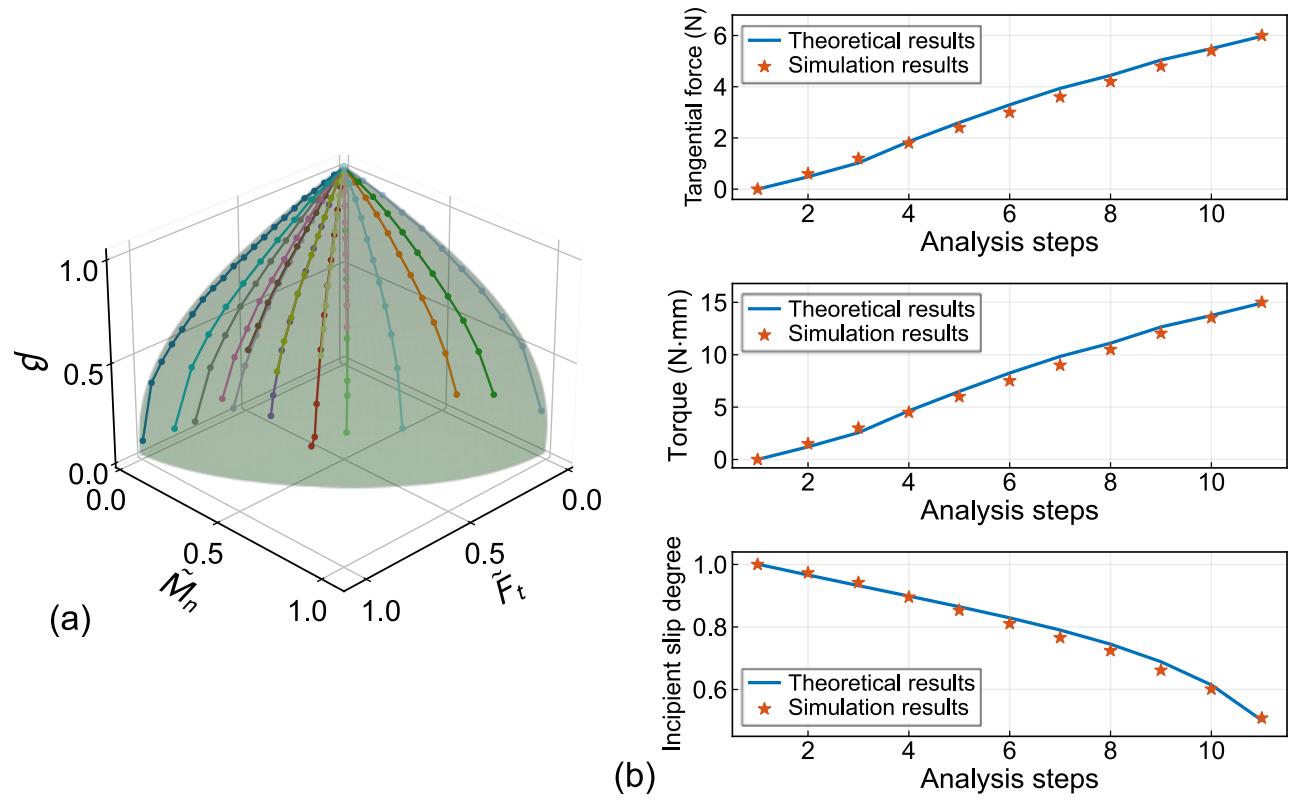

**Fig. 13.** Cases with coupled tangential force and torque. (a) Comparison between the finite-element trajectories and the quartic PTLS model. Different colors represent different groups. (b) Comparison between the quartic PTLS predictions and the simulation results using Case 7.

TABLE III
SIXTEEN DIFFERENT CONTACT CONDITIONS

| Cases | $F_T$ (N) | $M$ (N · mm) | Cases | $F_T$ (N) | $M$ (N · mm) |
|---|---|---|---|---|---|
| 1 | 8 | 0 | 9 | 7.75 | 5 |
| 2 | 0 | 34 | 10 | 4 | 27.5 |
| 3 | 6 | 10 | 11 | 2.5 | 30 |
| 4 | 7 | 10 | 12 | 1.5 | 32 |
| 5 | 4 | 18 | 13 | 6 | 27 |
| 6 | 7.5 | 7.5 | 14 | 7 | 25 |
| 7 | 6 | 15 | 15 | 7 | 17.5 |
| 8 | 5 | 18 | 16 | 7 | 12 |

2) Cases with coupled tangential force and torque.

As shown in Table III, 16 different per-fingertip loading cases are selected. These loading conditions share the same normal force of 20 N and friction coefficient of 0.4, while including different combinations of tangential force and torque. They cover discrete samples of the same family of TLSs in the first quadrant. After normalization, the 16 simulation results are plotted in the space $\{\tilde{\boldsymbol{x}}_i\}$. Fig. 13(a) presents a comparison between the simulation results and the quartic PTLS model. The 16 finite-element trajectories closely adhere to the quartic surface, and the constructed TLS accurately captures the frictional boundary under incipient slip with coupled loading. One set of measurements is selected for further analysis. For the three physical quantities, two of the ground-truth values are substituted into the quartic PTLS model to calculate the third quantity [see Fig. 13(b)], achieving low prediction errors across all loading steps (RMSE 0.194 N for force, 0.485 N·mm for torque, and 0.0155 for β, fourfold lower than the ellipsoidal approximation).

Besides, when $\beta$ is small, the errors become relatively larger. It has been previously demonstrated that the TLS theory converges to the classical LS theory as $\beta$ approaches zero. This phenomenon indicates that the discrepancy between the simulation and theoretical results of the TLS theory becomes most significant in the state closest to the LS theory. Therefore, the applicability and reliability of the TLS theory can be constrained based on the LS framework. In other words, the well-established results of LS can indirectly ensure the rationality of TLS when approaching macro slip.

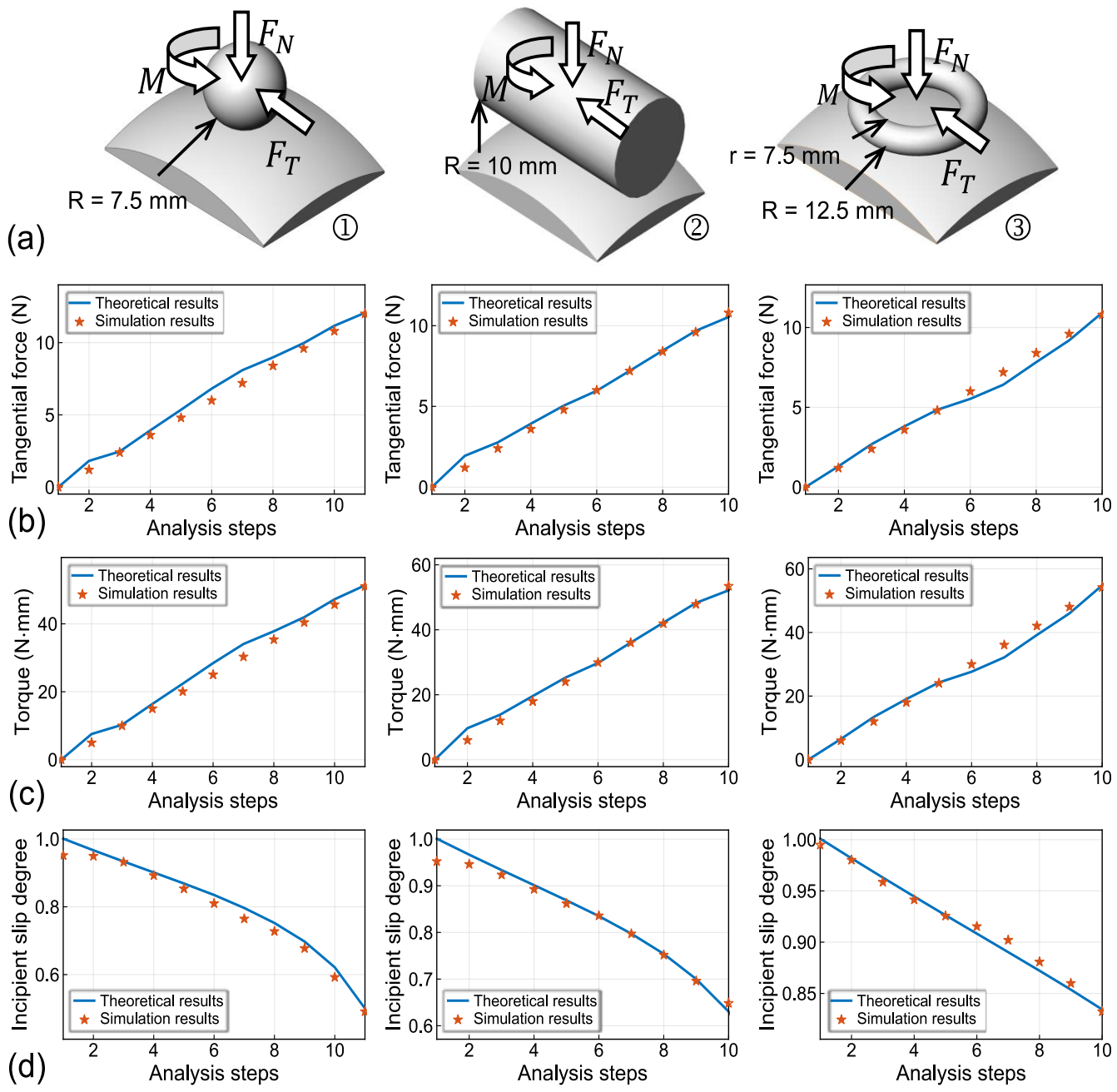

**Fig. 14.** Effect of contact geometry. (a) Simulation models (①–③: columns left to right). (b) Tangential force estimation based on TLS. (c) Torque estimation based on TLS. (d) Incipient slip degree estimation based on TLS.

3) Influence factor analysis.

To investigate the applicability of the proposed TLS theory, this subsection further compares the effects of different contact geometries and stiffness values on the prediction accuracy. First, the rigid cuboid is replaced by three contact objects with different geometries, as shown in Fig. 14(a). The first two objects are a rigid sphere and a rigid cylinder, while the third object is a toroidal surface. During the contact, a normal force of 50 N, a tangential force of 12 N, and a torque of 60 N·mm are applied. Using the quartic PTLS formulation in Section V-E and Appendix D, Fig. 14(b)–(d) compares the theoretical predictions with the simulation results for the three contact conditions. Since the geometries of the sphere and cylinder are close to the Hertz contact condition adopted in the TLS theory, the TLS theory provides accurate predictions for the first two cases. For the toroidal surface, whose planar projection forms a multiply connected region, deviations appear during intermediate slip progression as the contact geometry departs from a simply connected circular patch.

Furthermore, the rigid cuboid is replaced by a compliant cuboid, and three different Young’s moduli (1 MPa, 5 MPa, and 10 MPa) are considered, as shown in Fig. 15(a). Compared with rigid objects, compliant objects undergo finite deformation during contact, resulting in contact characteristics that violate the assumptions of the TLS theory. The simulation results in

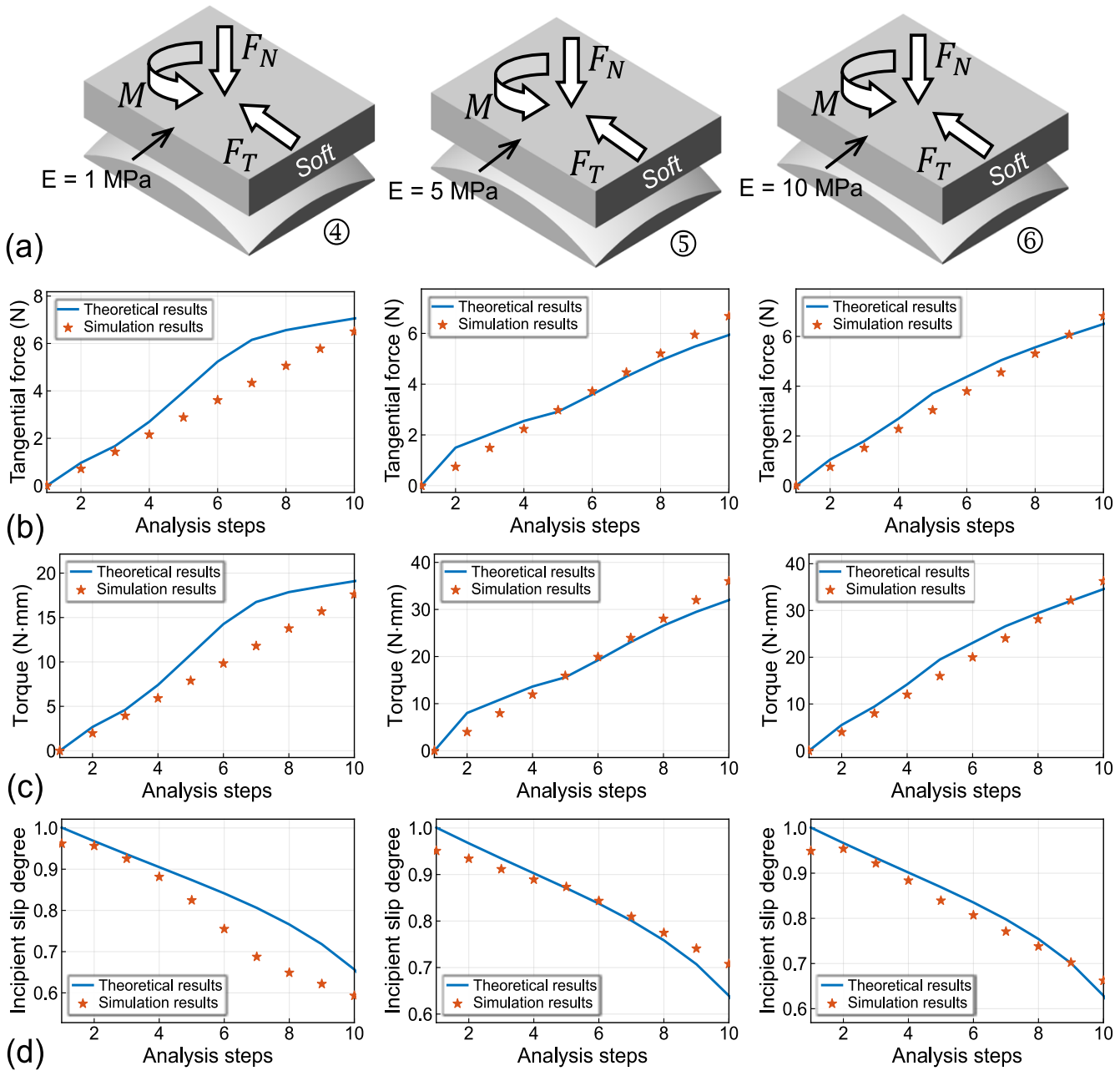

**Fig. 15.** Effect of contact stiffness. (a) Simulation models (④–⑥: columns left to right). (b) Tangential force estimation based on TLS. (c) Torque estimation based on TLS. (d) Incipient slip degree estimation based on TLS.

Fig. 15(b)–(d) show that the TLS theory remains effective when the Young's modulus of the contacted object is relatively high. However, as the object becomes softer, the influence of nonlinear terms in the measured results gradually increases, leading to high prediction errors.

The above discussion indicates that the proposed TLS theory is applicable to scenarios that satisfy the assumptions described in Section III. Regarding contact geometry, the prediction accuracy improves as the contact surface becomes closer to the Hertz contact condition. Regarding contact stiffness, prediction accuracy improves as the contacted object becomes stiffer relative to the 1 MPa elastomer skin (5 and 10 MPa), whereas significant deviations arise when the object is as compliant as the skin (1 MPa, modulus ratio 1:1), violating the rigid-indenter Hertzian assumption.

## VII. EXPERIMENTAL EVALUATION

Following the experimental setup in Section VII-A and the calibration and independent static benchtop validation in Section VII-B, Sections VII-C–VII-E validate the two TLS tasks defined in Section V-E on a robotic gripper. Section VII-C evaluates partial-slip estimation using the default quartic PTLS under calibrated $\mu$, inferring $\beta$ from measured $(F_n, F_t, M_n)$ with tactile $\beta$ as reference. Section VII-D evaluates online TTLS re-fitting and its accuracy–speed trade-off against PTLS. Section VII-E evaluates early friction-limit prediction under unknown $\mu$, comparing quartic PTLS, ellipsoidal PTLS, and three baselines.

### *A. Experimental Setup*

An experimental platform was built for real-robot validation [Fig. 16(a)], comprising a Franka Emika robotic arm, a two-finger DexHand parallel gripper, and two fingertip Tac3D vision-based tactile sensors. Robot motion was controlled via [52]. During each trial, an object was grasped eccentrically and lifted vertically at 1 mm/s to gradually increase tangential loading and induce incipient slip while synchronously recording tactile images and contact wrenches. Grasping positions were varied across trials to span different force–torque ratios, with 15–20 repetitions per condition.

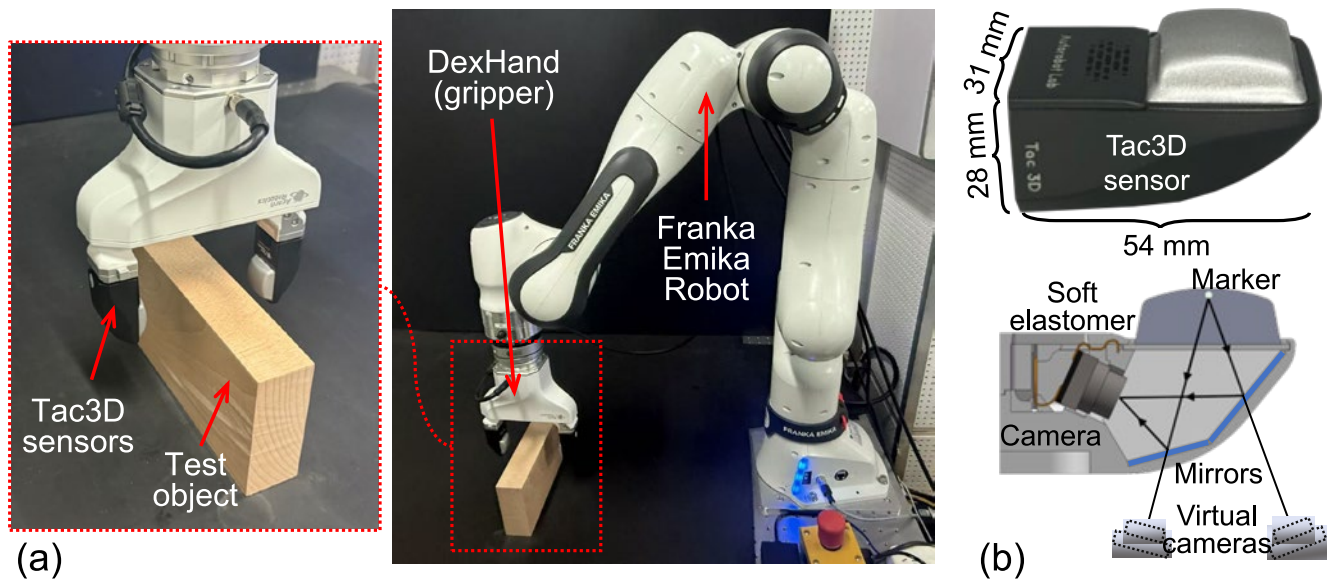

**Fig. 16.** Experimental validation. (a) Experimental setup. (b) Tac3D tactile sensor.

Tac3D sensors [51] measure normal force $F_n$, tangential force $F_t$, torque $M_n$, and incipient slip degree $\beta$. As shown in Fig. 16(b), each sensor tracks fiducial markers on a transparent elastomer via virtual stereo vision at 30 Hz, achieving three-axis force linearity better than 1.5% in the $x$–$y$ directions and 3% in the $z$-direction. Tac3D achieves incipient slip detection using the method proposed in [22]: local stick and slip regions are segmented from surface strain-rate extrema, and $\beta$ is computed from the stick-to-total contact area ratio.

### *B. Calibration and Static Testing*

A four-axis benchtop was built to calibrate the tactile sensor and validate the macro-slip limit [see Fig. 17(a)]. The force-reconstruction parameters of Tac3D were calibrated against the external F/T sensor following the procedure in [51], enabling detection of contact wrenches and slip fields. Across all tasks, the sensor parameters and normalized PTLS shape coefficients remain fixed offline, while the instantaneous contact wrench and contact radius $r_a$ (from the area of markers indented by $\Delta z \leq -0.05$ mm) are measured online. In slip estimation (Sections VII-C and VII-D), the friction coefficient $\mu$ is calibrated offline and tactile $\beta$ serves as the reference; in macro-slip limit prediction (the static tests below and Section VII-E), $\mu$ and macro-slip limits ($F_0$ and $M_0$) are unknown online, and tactile $\beta$ serves as an input to infer $\mu$.

In this section, the external F/T sensor directly provides contact wrenches, and the friction coefficient of contact is determined from the translation macro-slip trials as $\mu = F_0^{\text{meas}}/F_n$ (averaged across blocks), while remaining unknown during blind TLS prediction. For the calibrated-friction task in Section VII-C, static friction $\mu$ is pre-calibrated to set the force and torque scales (whereas Section VII-E estimates $\mu$ online under leave-one-trial-out reference calibration). For each object, the parallel gripper gradually increased its normal force until vertical sliding ceased; from symmetric two-finger equilibrium, $\mu = mg/(2F_n)$, where $m$ is the object mass, $g$ is gravitational acceleration, and $F_n$ is the single-finger normal force. Ten repetitions were averaged during the process.

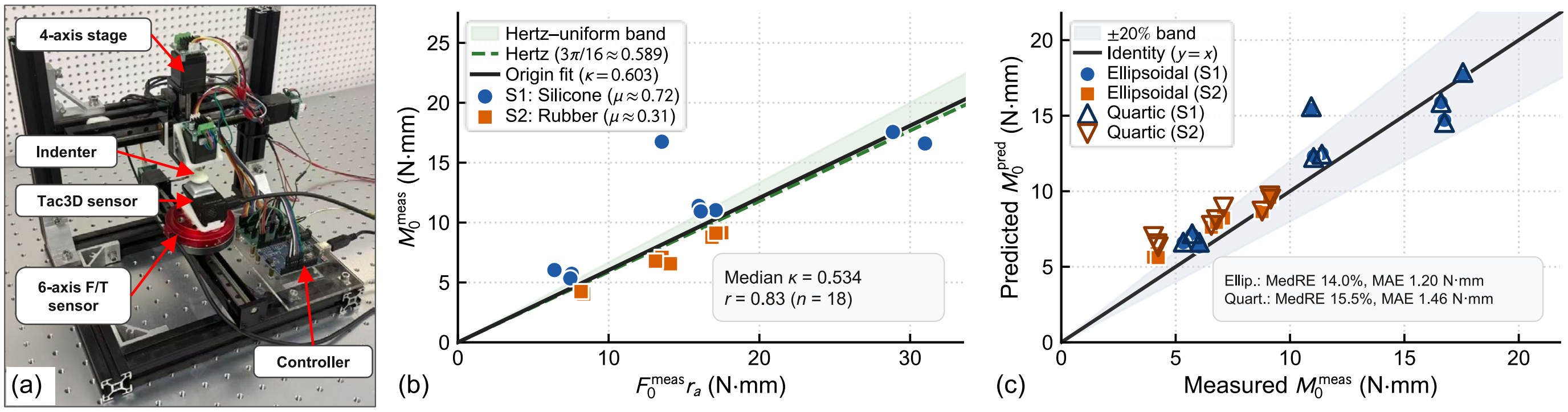

**Fig. 17.** Benchtop calibration and independent static macro-slip validation. (a) Four-axis benchtop with six-axis F/T sensor. (b) Independently measured macro-slip limit ($M_0^{meas}$ and $F_0^{meas}$). (c) Pre-slip PTLS predictions $M_0^{pred}$ and ground truth $M_0^{meas}$.

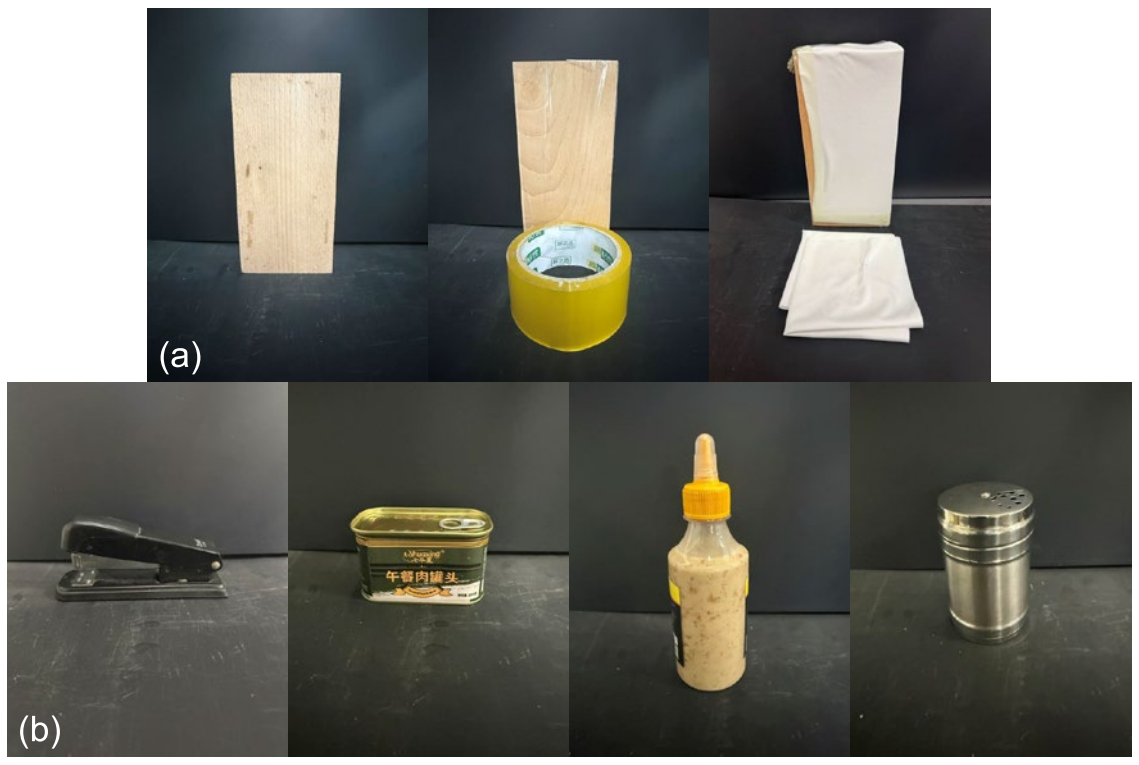

**Fig. 18.** Test objects. (a) Blocks with different surface textures. (b) Household objects with different shapes and materials.

Two contrasting surfaces, a silicone coating (S1, $\mu \approx 0.72$, $F_n \in \{2, 4, 6\}$ N) and a diamond-textured rubber (S2, $\mu \approx 0.31$, $F_n \in \{4, 6, 7.5\}$ N), were tested with three alternating-direction blocks per load. Each block consists of three separate trajectories: pure rotation for $M_0^{meas}$, pure translation for $F_0^{meas}$, and coupled tangential–torsional loading for blind TLS evaluation. Static macro-slip limits were detected at independent rigid-body kinematic slip onset. As shown in Fig. 17(b), $M_0^{meas}$ increases linearly with $F_0^{meas} r_a$ across both friction regimes, with an overall empirical slope closely aligned with the Hertzian scaling coefficient $3\pi/16 \approx 0.589$. Besides, with $\mu$ unknown and without access to the pure-torsion trajectory, both PTLS formulations reliably predict the independently measured torque limit $M_0^{meas}$ across both surfaces and normal loads [Fig. 17(c)]. Most moderate- and high-torque blocks cluster closely along the identity line within the ±20% band, and the lower-degree ellipsoidal PTLS exhibits slightly tighter consistency than the quartic PTLS under low-friction noise.

### *C. Quantitative Validation of PTLS Model*

This subsection validates the default quartic PTLS in estimating $\beta$ from the measured frictional wrench $(F_t, M_n)$ under calibrated force and torque scales, with tactile-image $\beta$ as the evaluation reference. A wooden block was eccentrically lifted through full stick, incipient slip, and macro sliding under two test series: 1) Five normal forces (4–8 N) were tested, where the frictional wrench $(F_t, M_n)$ measured by the tactile sensors was continuously recorded and input into the PTLS models (quartic PTLS and ellipsoidal PTLS) to estimate $\beta_{est}$ against tactile ground truth $\beta_{gt}$ [22] obtained from the tactile images; 2) Three different surface coverings [original wood, adhesive tape, and silk fabric; Fig. 18(a)] were selected to vary the friction coefficient while keeping contact geometry fixed.

TABLE IV
PREDICTION ERROR IN $\beta$ UNDER DIFFERENT NORMAL FORCES

| Normal force condition | Root mean square error (RMSE) | Mean absolute error (MAE) |
| --- | --- | --- |
| $F_n = 4$ N | 0.0734 | 0.0551 |
| $F_n = 5$ N | 0.0657 | 0.0461 |
| $F_n = 6$ N | 0.1327 | 0.1151 |
| $F_n = 7$ N | 0.0994 | 0.0820 |
| $F_n = 8$ N | 0.0878 | 0.0707 |

TABLE V
PREDICTION ERROR IN $\beta$ UNDER DIFFERENT FRICTION CONDITIONS

| Friction condition | Root mean square error (RMSE) | Mean absolute error (MAE) |
| --- | --- | --- |
| $\mu = 0.73$ | 0.1327 | 0.1151 |
| $\mu = 0.52$ | 0.0595 | 0.0444 |
| $\mu = 0.33$ | 0.1100 | 0.0857 |

Fig. 19(a) presents the comparison between the measurements under different nominal normal forces and the PTLS model. The measured frictional wrench data are generally distributed around the PTLS surface. Defining the signed error $\beta_{\mathrm{exp}} - \beta_{\mathrm{theory}}$ (tactile reference minus PTLS prediction) at each instant, Table IV reports per-load RMSE and MAE: RMSE ranges from 0.0657 (5 N) to 0.1327 (6 N), with pooled RMSE 0.0948 and MAE 0.0739 across 16,097 valid real-root frames (vs. 0.1137 and 0.0905 for the 3-parameter ellipsoidal PTLS). Also, Table V reports the $\beta$ prediction errors at $F_n = 6$ N across the three friction surfaces, with lowest RMSE (0.0595) and MAE (0.0444) at $\mu = 0.52$. Pooled accuracy across 31,082 valid observations reaches RMSE 0.0912 and MAE 0.0691, which is 19.1% lower RMSE than the ellipsoidal PTLS (0.1127) and corresponds to a mean absolute stick-radius discrepancy of 6.9% of the contact radius. Therefore, the proposed TLS theory can effectively describe the relationship between the frictional wrench and the incipient slip state.

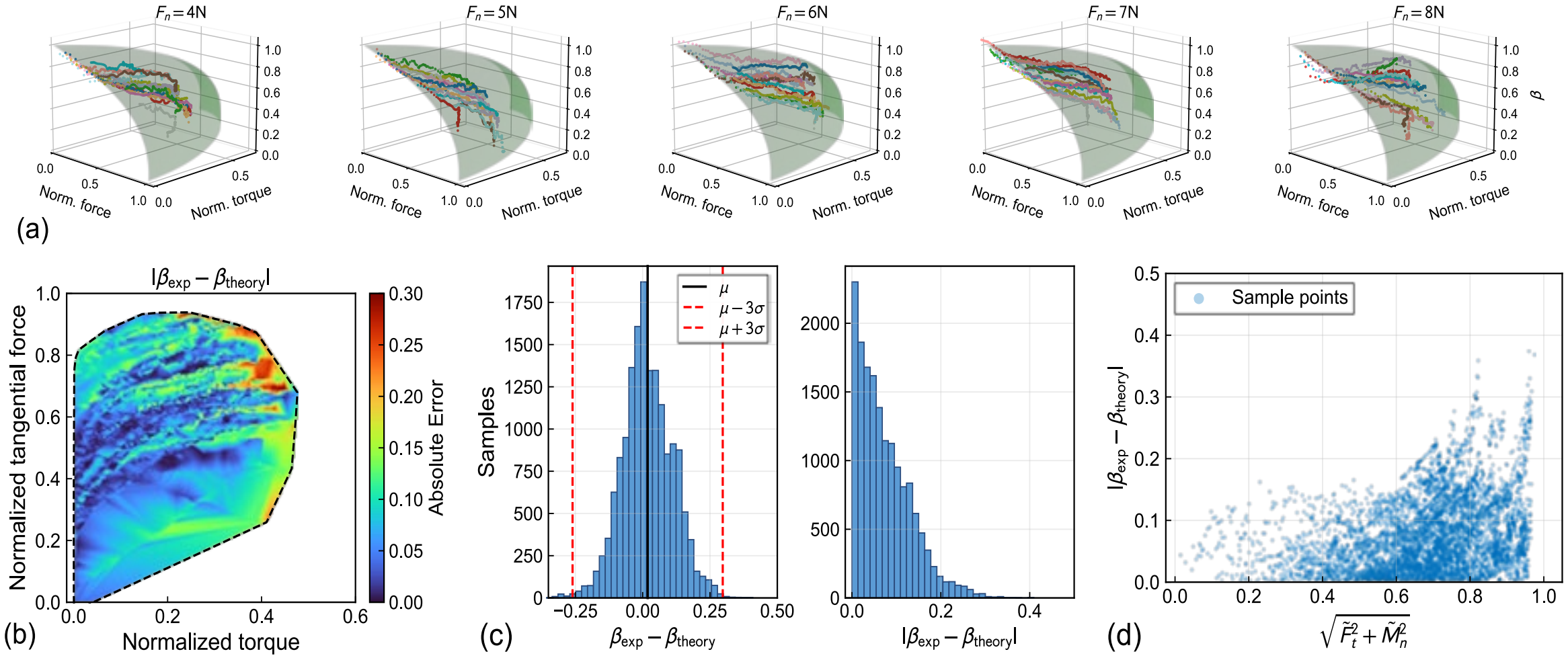

**Fig. 19.** Validation of incipient slip degree estimation. (a) Comparison between the experimental measurements under different normal forces and the quartic PTLS model. (b) Distribution of the incipient slip degree prediction error. (c) Statistical analysis of the prediction error. (d) Relationship between the prediction error and the Euclidean norm of the normalized friction wrench.

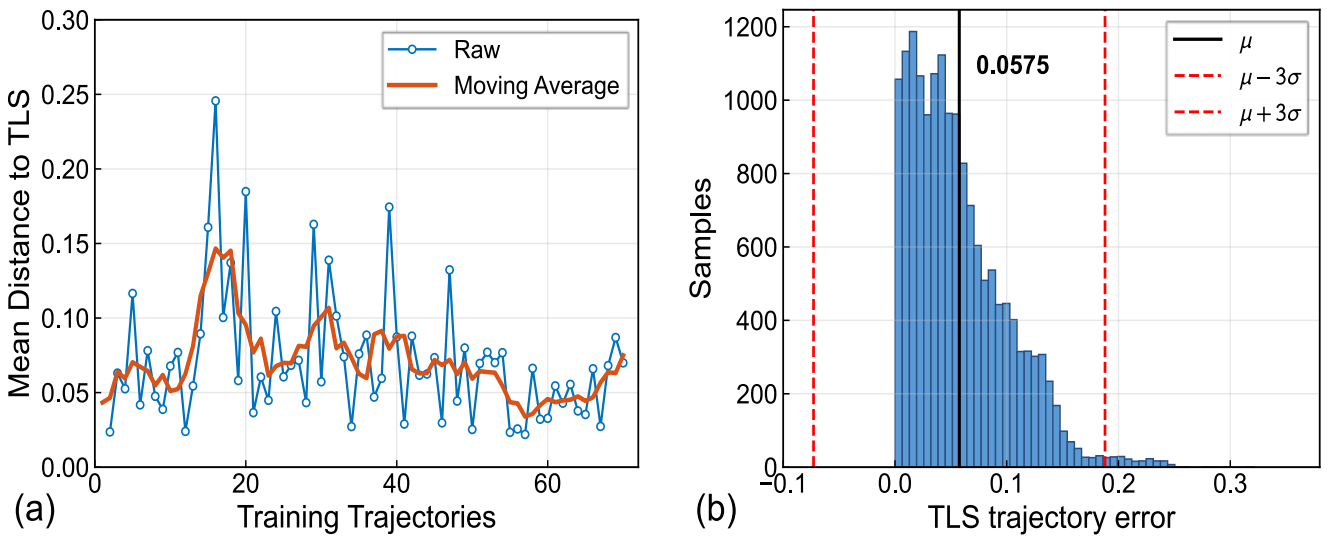

**Fig. 20.** Validation of online accuracy improvement of TTLS. (a) Evolution of prediction error with training trajectories. (b) Statistical analysis of the prediction error.

Besides, Fig. 19(b) maps the absolute $\beta$ error across normalized wrench space. Errors stay below ~0.1 over most of the interior and increase mainly near the outer macro-slip boundary, where larger elastomer deformation weakens the small-deformation assumption. In Fig. 19(c), the pooled 4–8 N signed error $\beta_{exp} - \beta_{theory}$ has mean +0.019, $\sigma = 0.093$, 67.8% of samples within $\pm\sigma$ (71.0% within ±0.10), and only 69 outliers beyond $\pm 3\sigma$ (0.43%). Thus, even without data-driven correction, the TLS model keeps the modeling error within an acceptable range. Fig. 19(d) further shows that the maximum error increases with the Euclidean norm of the normalized wrench, so accuracy is highest in the intermediate transition region under moderate stick–slip ratios.

## *D. Quantitative Validation of TTLS Model*

Continuing the calibrated partial-slip evaluation from Section VII-C, we conducted an online adaptation experiment using the TTLS model with $n = 2$ radial basis functions (12 parameters) to assess whether iterative parameter re-fitting improves accuracy across repeated grasps and to quantify its computational trade-off against PTLS. After each grasp, TTLS parameters were re-fitted on all prior trials and evaluated on subsequent predictions. As shown in Fig. 20(a), the initial error is small on limited homogeneous samples, briefly increases as contact-condition diversity grows, and then decreases steadily as online updates adapt to the broader distribution, eventually stabilizing near the initial accuracy. This confirms that online parameter adaptation improves TTLS curve-distance generalization across trials.

Fig. 20(b) shows the post-adaptation normalized scaled-wrench curve distance of the final TTLS model over all 70 trajectories (16,158 frames; mean 0.0575). To separate online adaptation from model parameterization out of sample, we ran a sequential one-step-ahead hold-out benchmark over the last 65 trials (14,912 candidate frames after 5-trial initialization, evaluated on each model's valid frames). Adapted TTLS yields the lowest mean curve distance (0.0684 vs. 0.0910–0.1327 for PTLS), but suffers early-trial overfitting on direct $\beta$ prediction (RMSE 0.1581). By contrast, fixed quartic PTLS achieves 0.0834 RMSE, and adaptation lowers PTLS RMSE to 0.0728–0.0797 (though adapted quartic curve distance rises from 0.0910 to 0.1327). Median updates take 1.60–4.97 ms for adapted PTLS versus 10.4 s for adapted TTLS, with sub-millisecond inference (0.025 ms ellipsoidal, 0.073 ms quartic, 0.111 ms TTLS; Python 3.8, Windows 11, Intel Core i7-12700H CPU), giving PTLS a clear real-time advantage.

## *E. Comparison of Friction Limit Prediction Performance*

Given the normalized TLS shape and contact radius, we use $\beta$ and the measured wrenches to estimate the unknown friction coefficient and predict the two macro-slip limits. Here tactile $\beta$ serves as an input, and four household objects with distinct shapes and materials [Fig. 18(b)] were lifted following Section VII-A. Since the grasping force fluctuates during lifting, both predicted and reference limits are treated as trajectories rather than constants. Fig. 21 illustrates representative ellipsoidal-PTLS trajectories for the four objects. At each sampling instant, we compare the predicted pure-force [Fig. 21(a)] and pure-torque [Fig. 21(b)] limits (colored solid curves) with reference limits (black dashed curves) obtained from a calibration that excludes the trial being evaluated. In most cases (68 of 80 sensor series), TLS predictions converge toward the reference

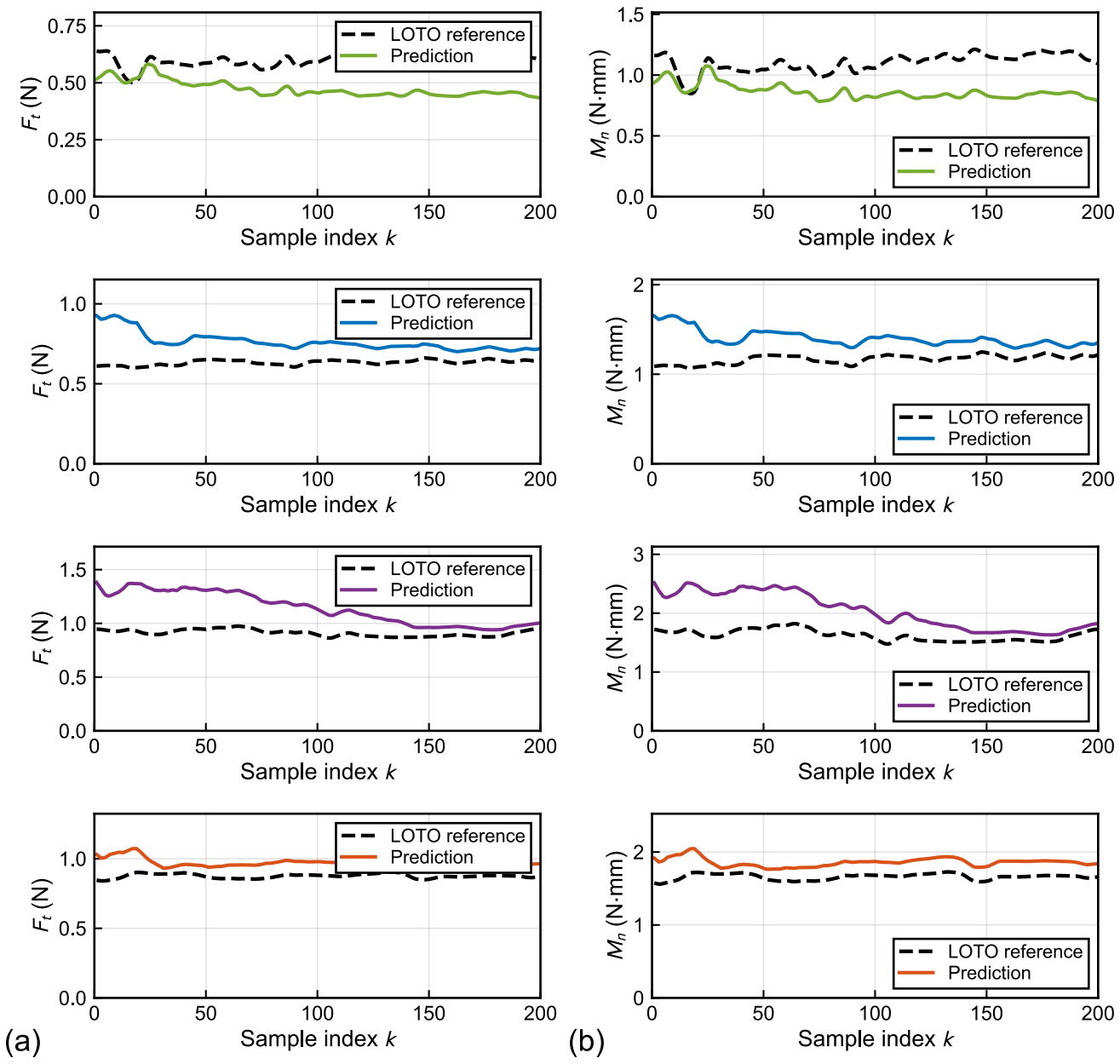

**Fig. 21.** Prediction of macro-slip friction limits using ellipsoidal PTLS from partial-slip observations during eccentric loading (first 200 frames of one representative trial per object; rows top-to-bottom: stapler, rectangular tin, sauce bottle, and metal can). (a) Tangential force limits. (b) Torsional moment limits.

limits as eccentric loading progresses.

We further compare TLS with three representative baselines for friction-limit estimation under the same eccentric loading protocol: 1) Classical LS, treating each partial-slip wrench as lying on the macro-slip boundary without using $\beta$; 2) Cattaneo–Mindlin/Jäger, linearly superposing the pure-tangential Cattaneo–Mindlin and pure-torsional Jäger analytical solutions; and 3) Slip detection, segmenting stick/slip zones from tactile early-slip cues to estimate $\mu$ from slip-region forces [52] before computing macro-slip limits.

The comparison uses the same four objects and trajectories (2 sensors × 10 trials/object; 80 series). TLS, classical LS, and slip detection identify a single $\mu$ to predict $F_{\max}^{\text{pred}} = \mu F_n$ and $M_{\max}^{\text{pred}} = 3\pi\mu F_n r_a/16$, whereas Cattaneo–Mindlin/Jäger estimates the two channels separately. Reference $\mu$ per object–sensor pair is obtained by shared leave-one-trial-out calibration from the $\beta = 0$ classical macro-slip boundary. The retained contact radius has median 3.06 mm, and mean reference $\mu$ is 0.78, 0.80, 1.09, and 0.90 for the stapler, rectangular tin, sauce bottle, and metal can, respectively.

Force and torque limits are evaluated through the relative errors $e_F = |F_{\max}^{\text{pred}} - F_{\max}^{\text{gt}}|/F_{\max}^{\text{gt}}$ and $e_M = |M_{\max}^{\text{pred}} - M_{\max}^{\text{gt}}|/M_{\max}^{\text{gt}}$, with success defined at 20% (primary) and 30% (secondary) thresholds. We also report force/torque average success rates (SR@20, SR@30) and median relative errors ($\text{MedRE}_F$, $\text{MedRE}_M$). Since the 4,950 partial-slip observations span 80 paired finger-sensor series across 40 physical grasps, Table VI aggregates left/right sensors per grasp and reports 40-grasp cluster means with two-sided t-based 95% confidence intervals ($n = 40$). Although the default quartic PTLS already surpasses all non-TLS baselines on SR@20 and SR@30, the compact 3-parameter ellipsoidal PTLS achieves markedly higher early-prediction accuracy (40-grasp SR@20 = 0.689, $\text{MedRE}_F$ = 0.188; observation-pooled 20% force-limit success 70.1% and $\text{MedRE}_F$ 10.3% vs. 23.8% and 28.6% for classical LS). All paired 40-grasp 95% confidence intervals comparing ellipsoidal TLS against the quartic model and all three baselines strictly exclude zero. By contrast, classical LS underestimates the limit by treating the current partial-slip wrench as if it lay on the macro-slip boundary; the Cattaneo–Mindlin/Jäger baseline is inconsistent across force and torque channels under eccentric loading; and slip detection underestimates $\mu$ because noisy per-taxel forces do not aggregate reliably.

TABLE VI
COMPARISON OF FRICTION-LIMIT PREDICTION METHODS

| **Method** | **SR@20** [95% CI] | **SR@30** [95% CI] | **$\text{MedRE}_F$** [95% CI] |
| --- | --- | --- | --- |
| **TLS (Ellipsoidal)** | **0.689** [0.586, 0.792] | **0.773** [0.675, 0.872] | **0.188** [0.130, 0.247] |
| TLS (Quartic) | 0.469 [0.371, 0.566] | 0.580 [0.484, 0.676] | 0.335 [0.211, 0.458] |
| Classical LS | 0.214 [0.131, 0.298] | 0.465 [0.367, 0.563] | 0.330 [0.288, 0.373] |
| CM / Jäger | 0.367 [0.315, 0.419] | 0.505 [0.449, 0.562] | 0.355* [0.300, 0.409] |
| Slip detection | 0.190 [0.100, 0.280] | 0.534 [0.414, 0.654] | 0.332 [0.288, 0.376] |

**Single-$\mu$: $MedRE_M = MedRE_F$; CM/Jäger: $MedRE_M$ = 0.318 [0.244, 0.393].*

TABLE VII
PER-OBJECT AVERAGE SUCCESS RATES UNDER A 20% RELATIVE-ERROR THRESHOLD

| **Object** | **TLS (Ellip.)** | **Classical LS** | **CM / Jäger** | **Slip detection** |
| --- | --- | --- | --- | --- |
| stapler | 0.398 | 0.249 | 0.222 | 0.269 |
| rectangular tin | 0.678 | 0.314 | 0.363 | 0.219 |
| sauce bottle | 0.718 | 0.156 | 0.388 | 0.067 |
| metal can | 0.961 | 0.226 | 0.402 | 0.155 |

Table VII reports per-object observation-pooled 20% success rates for ellipsoidal TLS, which leads on every object. The metal can achieves near-ceiling accuracy due to stable cross-trial $\mu$ and high tactile signal-to-noise ratio, whereas the stapler is most challenging due to larger contact variability. Classical LS and slip detection degrade sharply on the torsion-dominated sauce bottle, where Cattaneo–Mindlin/Jäger remains competitive only on torque while failing on force.

Stratifying by $\beta$ clarifies why the two PTLS forms complement each other: in scarce, noisy early-slip bins ($[0.80, 0.95)$ and $[0.70, 0.80)$), the steeper quartic slope amplifies tactile $\beta$ noise; once slip progresses ($\beta \in [0.10, 0.60)$), quartic PTLS converges to SR@30 = 0.770–0.904, closely matching ellipsoidal PTLS. Thus, the noise-robust ellipsoidal PTLS is preferable under scarce or noisy early-slip observations, whereas the quartic PTLS excels once observations stabilize or friction is calibrated (Sections VI and VII-C). Table VIII confirms that ellipsoidal TLS leads all baselines across $\beta < 0.80$ at the 30% threshold (0.735–0.912), trailing slip detection only slightly in the nearly sticking $[0.80, 0.95)$ bin. Table IX then measures how early this success becomes sustained on the force-limit channel across the evaluation indices, using the earliest index $k^*$ at which the prediction remains inside the 30% band, together with the corresponding $\beta(k^*)$ and $k^*/N$. TLS converges in the highest number of series (68/80) at the earliest contact state, classical LS becomes usable much later, and the Cattaneo–Mindlin/Jäger baseline converges only in a minority of trials.

TABLE VIII
AVERAGE SUCCESS RATES STRATIFIED BY THE INCIPIENT SLIP DEGREE UNDER A 30% RELATIVE-ERROR THRESHOLD

| $\beta$ interval | TLS (Ellip.) | Classical LS | CM / Jäger | Slip detection |
| --- | --- | --- | --- | --- |
| [0.10, 0.50) | 0.773 | 0.610 | 0.425 | 0.453 |
| [0.50, 0.60) | 0.912 | 0.677 | 0.477 | 0.577 |
| [0.60, 0.70) | 0.868 | 0.581 | 0.582 | 0.554 |
| [0.70, 0.80) | 0.735 | 0.407 | 0.562 | 0.591 |
| [0.80, 0.95) | 0.467 | 0.363 | 0.318 | 0.534 |

TABLE IX
EVALUATION OF EARLY-PREDICTION CAPABILITY

| Method | Converged series | median $\beta(k^*)$ | median $k^*/N$ |
| --- | --- | --- | --- |
| TLS (Ellip.) | 68 / 80 | 0.855 | 0.071 |
| Classical LS | 59 / 80 | 0.643 | 0.425 |
| CM / Jäger | 26 / 80 | 0.751 | 0.222 |
| Slip detection | 47 / 80 | 0.848 | 0.091 |

In conclusion, early friction-limit prediction under coupled loading requires both an explicit early-slip parameter and a joint force–torque limit surface. The unknown-$\mu$ classical LS baseline lacks the former and only approaches accuracy near macro slip; slip detection is limited by per-point noise; and analytical early-slip solutions handle pure loadings but not a consistent coupled limit. TLS satisfies both requirements while offering a practical trade-off between the noise-robust ellipsoidal PTLS and the high-accuracy quartic PTLS.

## VIII. CONCLUSION

Classical frictional contact models, including limit surface (LS) theory, bound the admissible frictional wrenches for planar contact before macro slip, but do not specify the partial-slip state at interior wrenches where stick and slip regions coexist. Starting from frictional contact mechanics, this article analyzes incipient slip under coupled tangential–torsional loading and introduces the transitional limit surface (TLS) as an extension of classical LS. TLS is a family of wrench boundaries parameterized by the incipient slip degree $\beta$; each member gives the admissible wrench at a prescribed partial-slip state, and the family converges to classical LS as the stick region vanishes.

To compute the TLS under coupled loading, a semi-analytical contact model is developed and solved with an accelerated projected-gradient method, yielding quantitative relations between the frictional wrench and the incipient slip degree. A theoretical TLS (TTLS) is constructed for analysis, and practical TLS (PTLS) models based on ellipsoidal and quartic fittings to numerical TTLS samples are introduced for efficient online use. Simulations and robot experiments with tactile sensing verify that TLS characterizes frictional boundaries throughout incipient slip and support early, open-loop prediction of macro-slip friction limits relative to analytical early-slip and slip-detection baselines.

The present formulation assumes symmetric pressure, near-circular contact, and a standard loading path. In practice, asymmetric pressure, viscoelasticity, and simultaneous normal–tangential loading can degrade accuracy; the equivalent-$\beta$ correction in Section V-D was not hardware-validated and remains future work. Promising directions include online geometry estimation from tactile sensing with dynamic TLS updates, extension to non-planar contacts and grasp-wrench-space methods, and closed-loop regulation of a TLS-based safety margin for active contact-stability control.

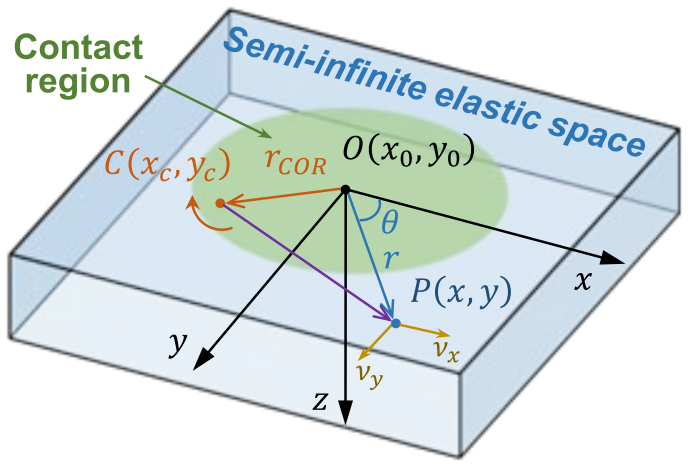

**Fig. 22.** Contact model of classical limit surface theory.

## APPENDIX A
## DERIVATION OF THE CLASSICAL LIMIT SURFACE

We revisit the derivation process of the limit surface theory [9], [10]. Under the Hertz contact, the motion behavior during relative sliding between a rigid object and an elastic skin is considered, as shown in Fig. 22. The center of pressure is selected as the origin of the coordinate system:

$$x_o = \frac{\iint_\Omega x\mu(x, y)f_z(x, y)\mathrm{d}x\mathrm{d}y}{\iint_\Omega \mu(x, y)f_z(x, y)\mathrm{d}x\mathrm{d}y} = 0, \tag{A1}$$

$$y_o = \frac{\iint_\Omega y\mu(x, y)f_z(x, y)\mathrm{d}x\mathrm{d}y}{\iint_\Omega \mu(x, y)f_z(x, y)\mathrm{d}x\mathrm{d}y} = 0, \tag{A2}$$

Besides, the instantaneous motion of the object has a center of rotation. Even for the case of pure translational sliding, the center of rotation can be regarded as a point at infinity relative to the center of pressure. Thus, the instantaneous velocity at an arbitrary point $P$ on the contact surface can be described by assuming a known distance $r_c$ between the two centers:

$$\boldsymbol{v} = \frac{\|\boldsymbol{v}(x, y)\|}{\sqrt{(x - x_c)^2 + (y - y_c)^2}} [y_c - y \quad x - x_c]^{\mathrm{T}}, \tag{A3}$$

and the shear traction distribution can be described as:

$$\begin{bmatrix} f_x(x, y) \\ f_y(x, y) \end{bmatrix} = -\mu f_z(x, y) \frac{\boldsymbol{v}}{\|\boldsymbol{v}\|}, \tag{A4}$$

and the contribution to the frictional moment is given by:

$$m(x,y) = -\mu f_z(x,y)\left[\frac{\boldsymbol{r} \times \boldsymbol{v}}{\|\boldsymbol{v}\|}\right], \tag{A5}$$

where $f_z(x,y)$ represents the normal force distribution. Therefore, the tangential force and frictional moment over the entire contact surface can be obtained through integration:

$$F_t^0(r_c) = \int_0^{2\pi}\int_0^{r_a} \mu f_z(r)\frac{r(r\cos\theta - r_c)}{\sqrt{r^2 + {r_c}^2 - 2r_c r\cos\theta}}\mathrm{d}r\mathrm{d}\theta, \tag{A6}$$

$$M_n^0(r_c) = \int_0^{2\pi}\int_0^{r_a} \mu f_z(r)\frac{r^2(r - r_c\cos\theta)}{\sqrt{r^2 + {r_c}^2 - 2r_c r\cos\theta}}\mathrm{d}r\mathrm{d}\theta, \tag{A7}$$

$$\text{where } r = \sqrt{x^2 + y^2}. \tag{A8}$$

In early studies [9], the simplest Hertz contact condition was considered. For more general cases, the power-law equation proposed by Xydas and Kao [11] describes the relationship between the contact radius and normal force as:

$$r_a = t{F_n}^{\gamma}, \tag{A9}$$

where $t$ and $\gamma$ are viscoelastic parameters determined by the material properties of the robotic skin. In addition, Ref. [11] provides a general expression for the pressure distribution considering hyperelastic effects:

$$f_z(r) = \xi_k\frac{F_n}{\pi r_a^2}\left[1 - \left(\frac{r}{r_a}\right)^k\right]^{\frac{1}{k}}, \tag{A10}$$

$$\text{where } \xi_k = \frac{3}{2}\frac{k\Gamma(3/k)}{\Gamma(1/k)\Gamma(2/k)}, \tag{A11}$$

$k$ and $\xi_k$ are hyperelastic parameters, and $\Gamma(\cdot)$ denotes the Gamma function. When $k = 2$, the formulation reduces to the classical Hertz contact formulation. Therefore, according to [14], Eqs. (A6)–(A7) can be reformulated as:

$$F_t^0(\tilde{r}_c) = \frac{\mu F_n \xi_k}{\pi}$$

$$\int_0^{2\pi}\int_0^1 \frac{\tilde{r}(\tilde{r}\cos\theta - \tilde{r}_c)(1 - \tilde{r}^k)^{1/k}}{\sqrt{\tilde{r}^2 + {\tilde{r}_c}^2 - 2\tilde{r}_c\tilde{r}\cos\theta}}\mathrm{d}\tilde{r}\mathrm{d}\theta, \tag{A12}$$

$$M_n^0(\tilde{r}_c) = \frac{\mu F_n \xi_k r_a}{\pi}$$

$$\int_0^{2\pi}\int_0^1 \frac{\tilde{r}^2(\tilde{r} - \tilde{r}_c\cos\theta)(1 - \tilde{r}^k)^{1/k}}{\sqrt{\tilde{r}^2 + {\tilde{r}_c}^2 - 2\tilde{r}_c\tilde{r}\cos\theta}}\mathrm{d}\tilde{r}\mathrm{d}\theta, \tag{A13}$$

where $\tilde{r} = r/r_a$ and $\tilde{r}_c = r_c/r_a$. The value of $r_c$ determines the corresponding values of $F_t$ and $M_n$.

Considering the symmetry, only the case where both components of the frictional wrench are positive (i.e., the first quadrant of the load space) is discussed. In this case, Eqs. (A12)–(A13) are single-valued functions of $|\tilde{r}_c| \in [0, +\infty)$. When $r_c$ approaches infinity and zero, respectively, $F_t$ and $M_n$ reach their maximum values:

$$\begin{cases} F_{t,max}^0 = \mu F_n \\ M_{n,max}^0 = \mu\kappa {F_n}^{\gamma+1} \end{cases}, \tag{A14}$$

$$\text{where } \kappa(k,t) = 2\xi_k\sigma_k t, \tag{A15}$$

$$\text{and } \sigma_k = \frac{1}{k}B\left(\frac{3}{k}, \frac{1}{k} + 1\right), \tag{A16}$$

$B(\cdot,\cdot)$ denotes the Beta function. Therefore, the frictional wrench can be represented in a normalized form as:

$$\tilde{\boldsymbol{q}}_0 = \left(\tilde{F}_t^0, \tilde{M}_n^0\right) = \left(\frac{F_t^0}{F_{t,max}^0}, \frac{M_n^0}{M_{n,max}^0}\right). \tag{A17}$$

When $r_c$ continuously varies within its range, $\tilde{q}_0$ is distributed along the curve $\psi_0$, as shown in Fig. 2(a). This curve corresponds to the LS curve obtained from the radial cross-section of the 3-D limit surface in the two-dimensional space.

The LS curve represents the boundary of planar friction at macro slip. Once this boundary is reached and the stick region vanishes, macro slip occurs. Previous studies usually approximate the LS using an elliptical formulation. A more accurate approach is to fit the frictional wrench using radial basis functions [15]:

$$\tilde{F}_t^0(\tilde{r}_c) = \sum_{i=1}^{n}\omega_{f_i}^0\left(\frac{2}{1 + e^{\alpha_{f_i}^0\left(\tilde{r}_c - \varsigma_{f_i}^0\right)}} - 1\right). \tag{A18}$$

$$\tilde{M}_n^0(\tilde{r}_c) = \sum_{i=1}^{n}\omega_{m_i}^0 e^{-\frac{\left(\tilde{r}_c - \varsigma_{m_i}^0\right)^2}{2\left(\alpha_{m_i}^0\right)^2}}. \tag{A19}$$

where $\omega_{f_i}^0$, $\omega_{m_i}^0$, $\alpha_{f_i}^0$, $\alpha_{m_i}^0$, $\varsigma_{f_i}^0$, and $\varsigma_{m_i}^0$ denote the fitting parameters, which can be obtained through nonlinear optimization based on numerical analysis results. A higher fitting order $n$ leads to smaller errors but also increases the risk of overfitting.

## APPENDIX B
## ACCELERATED PROJECTED-GRADIENT SOLVER

This appendix provides the explicit Cerruti influence kernel components and the discrete accelerated projected-gradient solver summarized in Sections IV-B and IV-C. For two contact points $p_i$ and $p_j$, the components of the symmetric Cerruti kernel $\boldsymbol{H}(i,j)$ [48] are given by:

$$\eta_{xx} = \frac{1}{2\pi G\rho}\left[(1 - \nu) + \frac{\nu\left(x_i - x_j\right)^2}{\rho^2}\right], \tag{B1}$$

$$\eta_{yy} = \frac{1}{2\pi G\rho}\left[(1 - \nu) + \frac{\nu\left(y_i - y_j\right)^2}{\rho^2}\right], \tag{B2}$$

$$\eta_{xy} = \frac{\nu\left(x_i - x_j\right)\left(y_i - y_j\right)}{2\pi G\rho^3}, \tag{B3}$$

$$\text{where } \rho = \sqrt{\left(x_i - x_j\right)^2 + \left(y_i - y_j\right)^2}. \tag{B4}$$

The contact interface is discretized into a mesh consisting of $N$ elements, each with a size of $2\Delta \times 2\Delta$. According to (10), the displacement–traction relationship can be rewritten in matrix

form as:

$$\begin{bmatrix} \boldsymbol{u}_x \\ \boldsymbol{u}_y \end{bmatrix} = \begin{bmatrix} \Theta_{xx} & \Theta_{xy} \\ \Theta_{xy} & \Theta_{yy} \end{bmatrix} \cdot \begin{bmatrix} \boldsymbol{f}_x \\ \boldsymbol{f}_y \end{bmatrix}, \tag{B5}$$

$$\Theta_{mn} = \begin{bmatrix} \overline{\eta}_{mn}(1,1) & \cdots & \overline{\eta}_{mn}(1,N) \\ \vdots & \ddots & \vdots \\ \overline{\eta}_{mn}(N,1) & \cdots & \overline{\eta}_{mn}(N,N) \end{bmatrix}, \; m,n \in \{x,y\}, \tag{B6}$$

where $\overline{\eta}$ is the cell-integrated form of the Cerruti kernel $\eta$:

$$\overline{\eta}_{mn}(k,i) = \int_{x_i-\Delta}^{x_i+\Delta} \int_{y_i-\Delta}^{y_i+\Delta} \eta_{mn}(k,j)\mathrm{d}y_j \mathrm{d}x_j . \tag{B7}$$

For the singular self-influence element ($\mathrm{k} = \mathrm{i}$), Eq. (B7) is evaluated analytically over the square cell $[-\Delta, \Delta] \times [-\Delta, \Delta]$ as $\overline{\eta}_{xx}(i,i) = \overline{\eta}_{yy}(i,i) = \frac{2\Delta(2-\nu)}{\pi \mathrm{G}} \ln(1 + \sqrt{2})$ and $\overline{\eta}_{xy}(i,i) = 0$; near-field off-diagonal pairs ($0 < \rho \leq 6\Delta$) are integrated via $2 \times 2$ Gauss–Legendre quadrature, and far-field pairs use midpoint evaluation. Since the grid is uniform, matrix–vector products with $\boldsymbol{\Theta}$ are computed exactly via zero-padded 2-D FFT convolution. According to Eq. (B5), the displacement of each discretized contact element can be written as:

$$\boldsymbol{u}_x^{(n)} = -\varphi_b [y_1 \;\; \cdots \;\; y_N]^{\mathrm{T}} + \left[ s_{x,1}^{(n)} \;\; \cdots \;\; s_{x,N}^{(n)} \right]^{\mathrm{T}}, \tag{B8}$$

$$\begin{aligned} \boldsymbol{u}_y^{(n)} = [\varepsilon_b + \varphi_b x_1 \;\; \cdots \;\; \varepsilon_b + \varphi_b x_N]^{\mathrm{T}} \\ + \left[ s_{y,1}^{(n)} \;\; \cdots \;\; s_{y,N}^{(n)} \right]^{\mathrm{T}}. \end{aligned} \tag{B9}$$

Equivalently, stacking $\boldsymbol{u}_{\mathrm{rigid}} = [-\varphi_b \boldsymbol{y};\, \varepsilon_b \mathbf{1} + \varphi_b \boldsymbol{x}]$, the discrete stick–slip contact problem [Eqs. (12)–(16)] is the strictly convex complementary potential energy minimization over the product of per-element Coulomb disks $\mathcal{C} = \prod \{ \|\boldsymbol{f}_k\| \leq \mu f_{z,k} \}$ (with $\boldsymbol{f}_k = 0$ whenever $f_{z,k} = 0$):

$$\begin{aligned} &\min_{\boldsymbol{f} \in \mathcal{C}} \Pi^*(\boldsymbol{f}) = \frac{1}{2} \boldsymbol{f}^{\mathrm{T}} \boldsymbol{\Theta} \boldsymbol{f} - \boldsymbol{u}_{\mathrm{rigid}}^{\mathrm{T}} \boldsymbol{f}, \\ &\nabla \Pi^*(\boldsymbol{f}) = \boldsymbol{\Theta} \boldsymbol{f} - \boldsymbol{u}_{\mathrm{rigid}} = \boldsymbol{s}(\boldsymbol{f}). \end{aligned} \tag{B10}$$

To solve Eq. (B10) while letting every element update its traction direction and stick–slip status freely, we employ Nesterov accelerated projected gradient (APG) with adaptive gradient restart. Starting from $\boldsymbol{y}^{(0)} = \boldsymbol{f}^{(0)}, t^{(0)} = 1$, after obtaining each projected iterate $\boldsymbol{f}^{(n)}$, the momentum weight and extrapolated point are updated as:

$$t^{(n)} = \frac{1 + \sqrt{1 + 4(t^{(n-1)})^2}}{2}, \;\; \gamma^{(n)} = \frac{t^{(n-1)} - 1}{t^{(n)}}, \tag{B11}$$

$$\boldsymbol{y}^{(n)} = \boldsymbol{f}^{(n)} + \gamma^{(n)} \left( \boldsymbol{f}^{(n)} - \boldsymbol{f}^{(n-1)} \right), \tag{B12}$$

with restart resetting $t^{(n)} = 1, \gamma^{(n)} = 0$ whenever $\left( \boldsymbol{y}^{(n-1)} - \boldsymbol{f}^{(n)} \right)^{\mathrm{T}} \left( \boldsymbol{f}^{(n)} - \boldsymbol{f}^{(n-1)} \right) > 0$. At step $n$, an unconstrained gradient trial traction is evaluated on every contact element:

$$\tilde{\boldsymbol{f}}^{(n)} = \boldsymbol{y}^{(n-1)} - \frac{1}{L_{\mathrm{FFT}}} \left( \boldsymbol{\Theta} \boldsymbol{y}^{(n-1)} - \boldsymbol{u}_{\mathrm{rigid}} \right), \tag{B13}$$

where the constant step bound $L_{\mathrm{FFT}}$ is computed directly from the peak $2 \times 2$ spectral eigenvalue of the zero-padded 2-D FFT kernel $\widehat{\boldsymbol{\Theta}}_{\mathrm{pad}}$:

$$L_{\mathrm{FFT}} = \max_{\omega} \lambda_{\max} \left( \widehat{\boldsymbol{\Theta}}_{\mathrm{pad}}(\omega) \right) \geq \lambda_{\max}(\boldsymbol{\Theta}). \tag{B14}$$

On the Table I grid, $L_{\mathrm{FFT}} = 1.686 \times 10^{-5}$ strictly upper-bounds $\lambda_{\max}(\boldsymbol{\Theta}) \approx 6.534 \times 10^{-6}$, guaranteeing monotone descent of the proximal step. Each element’s trial traction is then projected radially onto its local Coulomb disk:

$$f_{k,x}^{(n)} = \begin{cases} 0, & f_{z,k} = 0, \\ \tilde{f}_{k,x}^{(n)}, & \left\| \tilde{\boldsymbol{f}}_k^{(n)} \right\| \leq \mu f_{z,k}, \\ \mu f_{z,k} \dfrac{\tilde{f}_{k,x}^{(n)}}{\left\| \tilde{\boldsymbol{f}}_k^{(n)} \right\|}, & \left\| \tilde{\boldsymbol{f}}_k^{(n)} \right\| > \mu f_{z,k} > 0 \end{cases}, \tag{B15}$$

$$f_{k,y}^{(n)} = \begin{cases} 0, & f_{z,k} = 0, \\ \tilde{f}_{k,y}^{(n)}, & \left\| \tilde{\boldsymbol{f}}_k^{(n)} \right\| \leq \mu f_{z,k}, \\ \mu f_{z,k} \dfrac{\tilde{f}_{k,y}^{(n)}}{\left\| \tilde{\boldsymbol{f}}_k^{(n)} \right\|}, & \left\| \tilde{\boldsymbol{f}}_k^{(n)} \right\| > \mu f_{z,k} > 0 \end{cases}. \tag{B16}$$

At an exact fixed point $\boldsymbol{f} = \Pi_{\mathcal{C}} \left[ \boldsymbol{f} - \frac{1}{L_{\mathrm{FFT}}} \boldsymbol{s}(\boldsymbol{f}) \right]$ of Eqs. (B13)–(B16), every interior cell satisfies $\boldsymbol{s}_k = 0$, while every positive-pressure boundary cell with $\boldsymbol{s}_k \neq 0$ strictly satisfies $\boldsymbol{f}_k = -\mu f_{z,k} \frac{\boldsymbol{s}_k}{\|\boldsymbol{s}_k\|}$ and $\boldsymbol{f}_k \cdot \boldsymbol{s}_k < 0$, directly reconciling the discrete solver with Eq. (15).

During the $n$-th iteration, the total frictional wrench obtained from Eqs. (18)–(20) is expressed as:

$$F_t^{(n)} = F_y = 4\Delta^2 \sum_{k=1}^{N} f_{k,y}^{(n)}, \tag{B17}$$

$$M_n^{(n)} = M_z = 4\Delta^2 \sum_{k=1}^{N} \left[ -f_{k,x}^{(n)} y_k + f_{k,y}^{(n)} x_k \right]. \tag{B18}$$

Initially, fixed values of $\varepsilon_b$ and $\varphi_b$ are selected with zero initial traction (or warm-started from an adjacent load point). At each projected iterate $\boldsymbol{f}^{(n)}$, active-set diagnostics classify positive-pressure elements with $\|\boldsymbol{f}_k\| < (1 - 10^{-9}) \mu f_{z,k}$ as $\Omega_B$ and the remaining positive-pressure elements as $\Omega_S$. To verify stick-zone zero-slip and slip-zone Coulomb alignment simultaneously, we evaluate the projected gradient $\boldsymbol{g}_{\mathrm{proj,k}}^{(n)}$: $\boldsymbol{g}_{\mathrm{proj,k}} = 0$ where $f_{z,k} = 0$; $\boldsymbol{g}_{\mathrm{proj,k}} = \boldsymbol{s}_k$ on $\Omega_B$ or on $\Omega_S$ where $\boldsymbol{f}_k \cdot \boldsymbol{s}_k > 0$; and $\boldsymbol{g}_{\mathrm{proj,k}} = \boldsymbol{s}_k - \frac{\boldsymbol{s}_k \cdot \boldsymbol{f}_k}{\|\boldsymbol{f}_k\|^2} \boldsymbol{f}_k$ on $\Omega_S$ with $\boldsymbol{f}_k \cdot \boldsymbol{s}_k \leq 0$ (guaranteeing $\|\boldsymbol{f}_k\| > 0$). Convergence is accepted at $\boldsymbol{f}^{(n)}$ only when both the normalized KKT residual and the relative wrench change satisfy:

$$\begin{aligned} \varepsilon_{\mathrm{KKT}}^{(n)} &= \frac{\left\| \boldsymbol{g}_{\mathrm{proj}}^{(n)} \right\|_2}{\left\| \boldsymbol{u}_{\mathrm{rigid}} \right\|_2} < 10^{-5}, \\ \varepsilon_w^{(n)} &= \frac{\left\| \boldsymbol{w}_f^{(n)} - \boldsymbol{w}_f^{(n-1)} \right\|_2}{\max \left( \left\| \boldsymbol{w}_f^{(n)} \right\|_2, 10^{-12} \right)} < 10^{-6}. \end{aligned} \tag{B19}$$

A maximum iteration cap $n_{\max} = 1{,}000$ serves strictly as a non-convergence safeguard rather than a convergence criterion. Across all 10,000 nonzero states on the Table I grid, every case strictly satisfies Eq. (B19) (median 46 iterations; median per-case mean traction–slip alignment error $0.0054^\circ$, max $0.191^\circ$). A five-level mesh-refinement check ($R = 12 - 60$) further confirms grid convergence, altering normalized wrenches by $\leq 0.014\%$ and $\beta$ by $\leq 0.0019$ between $R = 40$ and $60$.

## APPENDIX C
## UNIQUENESS AND BOUNDARY NESTING ANALYSIS

1) Discrete equilibrium and wrench-level uniqueness: For fixed normal pressure $p(r)$, the Coulomb constraint set $\mathcal{C} = \prod\{\|\boldsymbol{f}_k\| \leq \mu f_{z,k}\}$ is nonempty, compact, and convex, and the discrete Cerruti compliance matrix $\boldsymbol{\Theta}$ is symmetric positive definite (minimum odd-circulant eigenvalue lower bound $\lambda_{\min} \geq 3.46 \times 10^{-8}$ across $\mathrm{R} = 12 - 60$ ). Hence the complementary potential energy $\Pi^*(\boldsymbol{f})$ in Eq. (B10) is strictly convex and admits a unique discrete minimizer $\boldsymbol{f}^*$ for every prescribed $\boldsymbol{d} = (\varepsilon_b, \varphi_b)^{\mathrm{T}}$. Writing the rigid displacement as $\boldsymbol{u}_{\mathrm{rigid}} = \mathbf{H}\boldsymbol{d}$ and the work-conjugate wrench as $\boldsymbol{w} = (F_t, M_n)^{\mathrm{T}} = 4\Delta^2 \mathbf{H}^{\mathrm{T}}\boldsymbol{f}$ , summing the first-order optimality variational inequalities of any two exact solutions at the same normal pressure gives:

$$(\boldsymbol{d}_2 - \boldsymbol{d}_1)^{\mathrm{T}}(\boldsymbol{w}_2 - \boldsymbol{w}_1) \geq 4\Delta^2 \left(\boldsymbol{f}_2 - \boldsymbol{f}_1\right)^{\mathrm{T}} \boldsymbol{\Theta} \left(\boldsymbol{f}_2 - \boldsymbol{f}_1\right) \geq 0. \quad \text{(C1)}$$

Whenever two attainable wrenches coincide ($\boldsymbol{w}_1 = \boldsymbol{w}_2$), positive definiteness of $\boldsymbol{\Theta}$ forces $\boldsymbol{f}_1 = \boldsymbol{f}_2$ and hence an identical discrete $\beta_h$ under the fixed counting rule in Eq. (21). Conversely, because $\beta_h = \sqrt{N_B/N}$ takes discrete values on a finite mesh, distinct nearby radii along a fixed wrench bearing can share the same integer stick count; constant-$\beta$ fitted contours therefore represent finite-resolution slice envelopes.

2) Boundary ordering and nesting: On the pure-loading axes, the analytical benchmarks decrease strictly with $\beta$ [$g_1{}'(\beta) = -3\beta^2 < 0$ and $g_2{}'(\beta) < 0$ on $(0,1)$]. Across the coupled first quadrant, the five polar degree-4 least-squares curves in Fig. 8(a) ($\beta \in \{0,0.2,0.4,0.6,0.8\}$) are strictly ordered everywhere on $\theta \in [0, \pi/2]$ with positive minimum adjacent radial gaps of 0.00360, 0.03120, 0.11163, and 0.27638. Raw discrete slices nevertheless exhibit finite-width scatter and angular-bin overlap near macro slip, so these ordered sections do not prove global strict nesting of all continuum constant-$\beta$ contours. Likewise, because the algebraic PTLS fits in Section V-E and Appendix D do not impose radial-derivative constraints, both exhibit minor outward excursions relative to their own $\beta = 0$ sections on the pure-torsion side: at most 0.13% ($\beta \approx 0.050$) for the unit-intercept ellipsoid and 0.72% ($\beta \approx 0.121$) for the unconstrained quartic, whereas fixed-$\beta$ radial uniqueness is verified numerically on $\beta \in [0,1)$.

## APPENDIX D
## QUARTIC SURFACE PTLS FORMULATION

Existing studies have also employed fourth-order polynomial models to fit the profiles of LSs [13], [17]. A homogeneous degree-4 quartic surface is adopted to describe the envelope of the sampled data as follows:

$$\chi_3(\widetilde{\boldsymbol{x}}_i) = \sum_{j=1}^{15} a_j \phi_j(\widetilde{\boldsymbol{x}}_i) = \left(\boldsymbol{\phi}_q(\widetilde{\boldsymbol{x}}_i)\right)^{\mathrm{T}} \boldsymbol{a}_q. \quad \text{(D1)}$$

The obtained result is shown in Fig. 9(c). Here $\boldsymbol{a}_q = [a_1, \ldots, a_{15}]^{\mathrm{T}} \in \mathbb{R}^{15}$ collects the unknown coefficients, and $\boldsymbol{\phi}_q(\widetilde{\boldsymbol{x}}_i) \in \mathbb{R}^{15}$ contains the 15 unique homogeneous degree-4 monomials of $\widetilde{\boldsymbol{x}}_i = [\tilde{x}_{i,1}, \tilde{x}_{i,2}, \tilde{x}_{i,3}]^{\mathrm{T}}$:

$$\begin{aligned}
\boldsymbol{\phi}_q(\widetilde{\boldsymbol{x}}_i) = [&\tilde{x}_{i,1}^4, \tilde{x}_{i,1}^3\tilde{x}_{i,2}, \tilde{x}_{i,1}^3\tilde{x}_{i,3}, \tilde{x}_{i,1}^2\tilde{x}_{i,2}^2, \tilde{x}_{i,1}^2\tilde{x}_{i,2}\tilde{x}_{i,3}, \\
&\tilde{x}_{i,1}^2\tilde{x}_{i,3}^2, \tilde{x}_{i,1}\tilde{x}_{i,2}^3, \tilde{x}_{i,1}\tilde{x}_{i,2}^2\tilde{x}_{i,3}, \tilde{x}_{i,1}\tilde{x}_{i,2}\tilde{x}_{i,3}^2, \tilde{x}_{i,1}\tilde{x}_{i,3}^3, \\
&\tilde{x}_{i,2}^4, \tilde{x}_{i,2}^3\tilde{x}_{i,3}, \tilde{x}_{i,2}^2\tilde{x}_{i,3}^2, \tilde{x}_{i,2}\tilde{x}_{i,3}^3, \tilde{x}_{i,3}^4]^{\mathrm{T}}. \quad \text{(D2)}
\end{aligned}$$

Stacking $\boldsymbol{\phi}_q(\widetilde{\boldsymbol{x}}_i)$ over all $N$ sampled states yields the full-column-rank design matrix and target vector:

$$\begin{aligned}
\boldsymbol{\Phi}_q = [\boldsymbol{\phi}_q(\widetilde{\boldsymbol{x}}_1), \ldots, \boldsymbol{\phi}_q(\widetilde{\boldsymbol{x}}_N)]^{\mathrm{T}} \in \mathbb{R}^{N \times 15}, \\
\mathbf{1}_N = [1, \ldots, 1]^{\mathrm{T}} \in \mathbb{R}^N. \quad \text{(D3)}
\end{aligned}$$

The ordinary least-squares fitting problem is formulated as:

$$\min_{\boldsymbol{a}_q \in \mathbb{R}^{15}} \frac{1}{2} \sum_{i=1}^{N} \left(\chi_3(\widetilde{\boldsymbol{x}}_i) - 1\right)^2 = \min_{\boldsymbol{a}_q \in \mathbb{R}^{15}} \frac{1}{2} \left\|\boldsymbol{\Phi}_q \boldsymbol{a}_q - \mathbf{1}_N\right\|_2^2. \quad \text{(D4)}$$

According to the optimality condition in Eq. (D4), the solution can be obtained as:

$$\boldsymbol{a}_q = \left(\boldsymbol{\Phi}_q{}^{\mathrm{T}} \boldsymbol{\Phi}_q\right)^{-1} \boldsymbol{\Phi}_q{}^{\mathrm{T}} \mathbf{1}_N. \quad \text{(D5)}$$

As in the ellipsoidal fit, $\boldsymbol{\Phi}_q \boldsymbol{a}_q \approx \mathbf{1}_N$ is computed via QR factorization, which agrees with the normal-equation solution in Eq. (D5) with maximum absolute coefficient difference below $5 \times 10^{-13}$. On the Table I Hertzian grid, $\boldsymbol{a}_q = [0.9825, 0.3132, -0.2480, 2.8362, -0.4992, 1.8248, -0.0334, 0.6375, -2.2470, 1.2566, 1.0342, -0.4653, 1.6998, 1.0539, 0.9962]^{\mathrm{T}}$. During online inference with the quartic PTLS, $\beta$ inversion selects the largest real root in [0, 1] (filtering out observations with no real root in [0, 1]), while inverse-friction scale estimation selects the smallest positive real root.

## REFERENCES

[1] Q. Le Lidec, W. Jallet, L. Montaut, I. Laptev, C. Schmid, and J. Carpentier, “Contact models in robotics: A comparative analysis,” *IEEE Trans. Robot.*, vol. 40, pp. 3716–3733, Jan. 2024.

[2] Z. Liu and R. D. Howe, “Beyond Coulomb: Stochastic friction models for practical grasping and manipulation,” *IEEE Robot. Autom. Lett.*, vol. 8, no. 8, pp. 5140–5147, Jul. 2023.

[3] Y. Shirai, D. K. Jha, and A. U. Raghunathan, “Robust pivoting manipulation using contact implicit bilevel optimization,” *IEEE Trans. Robot.*, vol. 40, pp. 3425–3444, Jan. 2024.

[4] J. Lloyd and N. F. Lepora, “Pose-and-shear-based tactile servoing,” *Int. J. Robot. Res.*, vol. 43, no. 7, pp. 1024–1055, Jan. 2024.

[5] X. Yi, A. Dang, and N. Fazeli, “Dual asymmetric limit surfaces and their applications to planar manipulation,” *Auton. Robots*, vol. 48, no. 7, Oct. 2024.

[6] G. Romualdi, S. Dafarra, and D. Pucci, “Modeling of visco-elastic environments for humanoid robot motion control,” *IEEE Robot. Autom. Lett.*, vol. 6, no. 3, pp. 4289–4296, Mar. 2021.

[7] M. A. Roa and R. Suárez, “Grasp quality measures: review and performance,” *Auton. Robots*, vol. 38, no. 1, pp. 65–88, Jul. 2014.

[8] J. Mahler et al., “Learning ambidextrous robot grasping policies,” *Sci. Robot.*, vol. 4, no. 26, Jan. 2019.

[9] S. Goyal, A. Ruina, and J. Papadopoulos, “Planar sliding with dry friction Part 1. Limit surface and moment function,” *Wear*, vol. 143, no. 2, pp. 307–330, Mar. 1991.

[10] R. D. Howe and M. R. Cutkosky, “Practical force-motion models for sliding manipulation,” *Int. J. Robot. Res.*, vol. 15, no. 6, pp. 557–572, Dec. 1996.

[11] N. Xydas and I. Kao, “Modeling of contact mechanics and friction limit surfaces for soft fingers in robotics, with experimental results,” *Int. J. Robot. Res.*, vol. 18, no. 9, pp. 941–950, Sep. 1999.

[12] J. Shi, J. Z. Woodruff, P. B. Umbanhowar, and K. M. Lynch, “Dynamic in-hand sliding manipulation,” *IEEE Trans. Robot.*, vol. 33, no. 4, pp. 778–795, Apr. 2017.

[13] M. M. G. Ardakani, J. Bimbo, and D. Prattichizzo, “Quasi-static analysis of planar sliding using friction patches,” *Int. J. Robot. Res.*, vol. 39, no. 14, pp. 1775–1795, Dec. 2020.

[14] M. Costanzo, G. De Maria, and C. Natale, “Two-fingered in-hand object handling based on force/tactile feedback,” *IEEE Trans. Robot.*, vol. 36, no. 1, pp. 157–173, Feb. 2020.

[15] R. Holladay, T. Lozano-Pérez, and A. Rodriguez, “Robust planning for multi-stage forceful manipulation,” *Int. J. Robot. Res.*, vol. 43, no. 3, pp. 330–353, Dec. 2023.

[16] P. Tiezzi and I. Kao, “Modeling of viscoelastic contacts and evolution of limit surface for robotic contact interface,” *IEEE Trans. Robot.*, vol. 23, no. 2, pp. 206–217, Apr. 2007.

[17] J. Xu, T. Aykut, D. Ma, and E. Steinbach, “6DLS: Modeling nonplanar frictional surface contacts for grasping using 6-D limit surfaces,” *IEEE Trans. Robot.*, vol. 37, no. 6, pp. 2099–2116, May 2021.

[18] G. A. Waltersson and Y. Karayiannidis, “Planar friction modeling with LuGre dynamics and limit surfaces,” *IEEE Trans. Robot.*, vol. 40, pp. 3166–3180, Jan. 2024.

[19] W. Chen, H. Khamis, I. Birznieks, N. F. Lepora, and S. J. Redmond, “Tactile sensors for friction estimation and incipient slip detection—toward dexterous robotic manipulation: A review,” *IEEE Sensors J.*, vol. 18, no. 22, pp. 9049–9064, Sep. 2018.

[20] V. L. Popov, Contact mechanics and friction. Berlin, Springer Berlin Heidelberg, 2010.

[21] R. Sui, L. Zhang, T. Li, and Y. Jiang, “Incipient slip detection method for soft objects with vision-based tactile sensor,” *Measurement*, vol. 203, p. 111906, Sep. 2022.

[22] M. Li, L. Zhang, Q. Huang, T. Li, and Y. Jiang, “Modeling, simulation, and application of spatio-temporal characteristics detection in incipient slip,” *IEEE Trans. Autom. Sci. Eng.*, vol. 23, pp. 11502-11521, Jun. 2026.

[23] J. Zhou, M. T. Mason, R. Paolini, and D. Bagnell, “A convex polynomial model for planar sliding mechanics: theory, application, and experimental validation,” *Int. J. Robot. Res.*, vol. 37, no. 2–3, pp. 249–265, Feb. 2018.

[24] A. Cavallo, M. Costanzo, G. De Maria, and C. Natale, “Modeling and slipping control of a planar slider,” *Automatica*, vol. 115, p. 108875, Feb. 2020.

[25] P. R. Dahl, “Solid friction damping of mechanical vibrations,” *AIAA J.*, vol. 14, no. 12, pp. 1675–1682, Dec. 1976.

[26] K. J. Åström and C. Canudas-de-Wit, “Revisiting the LuGre friction model,” *IEEE Control Syst. Mag.*, vol. 28, no. 6, pp. 101–114, Dec. 2008.

[27] F. Marques, Ł. Woliński, M. Wojtyra, J. Malczyk, and P. Flores, “An investigation of a novel LuGre-based friction force model,” *Mech. Mach. Theory*, vol. 166, Art. no. 104493, Dec. 2021.

[28] C. Gu, S. Liu, W. Bao, D. Meng and S. Yang, “End-effector trajectory tracking control of stacking robot based on LuGre model,” *IEEE/ASME Trans. Mechatronics*, vol. 30, no. 6, pp. 6373-6384, Dec. 2025.

[29] A. Fakhari, M. Keshmiri, and I. Kao, “Development of realistic pressure distribution and friction limit surface for Soft-finger contact interface of robotic hands,” *J. Intell. Robot. Syst.*, vol. 82, no. 1, pp. 39–50, Sep. 2015.

[30] S. H. Bakhy, “Modeling of contact pressure distribution and friction limit surfaces for soft fingers in robotic grasping,” *Robotica*, vol. 32, no. 7, pp. 1005–1015, Jan. 2014.

[31] M. Ciocarlie, C. Lackner, and P. Allen, “Soft finger model with adaptive contact geometry for grasping and manipulation tasks,” *Proc. 2nd Joint EuroHaptics Conf. Symp. Haptic Interfaces Virtual Environ. Teleoperator Syst. (WHC'07)*, Tsukuba, Japan, 2007, pp. 219-224.

[32] M. Danielczuk, J. Xu, J. Mahler, M. Matl, N. Chentanez, and K. Goldberg, “REACH: Reducing false negatives in robot grasp planning with a robust efficient area contact hypothesis model,” in *Springer Proc. Adv. Robot.*, 2022, pp. 757–772.

[33] V. A. Ho and S. Hirai, Mechanics of localized slippage in tactile sensing. New York, NY, USA: Springer, 2014.

[34] C. Cattaneo, “Sul contatto di due corpi elastici: Distribuzione locale degli sforzi,” *Rend. Accad. Naz. Lincei*, ser. 6, vol. 27, pp. 342–348, 434–436, 474–478, 1938.

[35] D. Nowell, D. A. Hills, and A. Sackfield, “Contact of dissimilar elastic cylinders under normal and tangential loading,” *J. Mech. Phys. Solids*, vol. 36, no. 1, pp. 59–75, Jan. 1988.

[36] J. L. Lubkin, “The torsion of elastic spheres in contact,” J. Appl. Mech., vol. 18, no. 2, pp. 183–187, Jun. 1951.

[37] J. Jäger, “Torsional impact of elastic spheres,” *Arch. Appl. Mech.*, vol. 64, no. 4, pp. 235–248, May 1994.

[38] J. Jäger, “Axi-symmetric bodies of equal material in contact under torsion or shift,” *Arch. Appl. Mech.*, vol. 65, no. 7, pp. 478-487, May 1995.

[39] C. Liu and B. Paul, “Fully developed sliding of rough surfaces,” *J. Tribol.*, vol. 111, no. 3, pp. 445–451, Jul. 1989.

[40] B. Xu and Y. Jiang, “Elastic-plastic finite element analysis of partial slip rolling contact,” *J. Tribol.*, vol. 124, no. 1, pp. 20–26, Mar. 2001.

[41] L. Kogut and I. Etsion, “A semi-analytical solution for the sliding inception of a spherical contact,” *J. Tribol.*, vol. 125, no. 3, pp. 499–506, Jun. 2003.

[42] V. Brizmer, Y. Kligerman, and I. Etsion, “The effect of contact conditions and material properties on the elasticity terminus of a spherical contact,” *Int. J. Solids Struct.*, vol. 43, no. 18–19, pp. 5736–5749, Sep. 2005.

[43] V. Brizmer, Y. Kligerman, and I. Etsion, “Elastic–plastic spherical contact under combined normal and tangential loading in full stick,” *Tribol. Lett.*, vol. 25, no. 1, pp. 61–70, Nov. 2006.

[44] W. W. Chen and Q. J. Wang, “A numerical model for the point contact of dissimilar materials considering tangential tractions,” *Mech. Mater.*, vol. 40, no. 11, pp. 936–948, Jun. 2008.

[45] C. H. Liu, Y.-H. Lin, and P.-H. Lin, “A numerical analysis of partial slip problems under Hertzian contacts,” *Meccanica*, vol. 42, no. 2, pp. 197–206, Feb. 2007.

[46] Z.-J. Wang, W.-Z. Wang, H. Wang, D. Zhu, and Y.-Z. Hu, “Partial slip contact analysis on three-dimensional elastic layered half space,” *J. Tribol.*, vol. 132, no. 2, Mar. 2010.

[47] Z. Wang, F. Meng, K. Xiao, J. Wang, and W. Wang, “Numerical analysis of partial slip contact under a tangential force and a twisting moment,” *Proc. Inst. Mech. Eng., Part J, J. Eng. Tribol.*, vol. 225, no. 2, pp. 72–83, Feb. 2011.

[48] K. L. Johnson, Contact Mechanics. Cambridge, U.K.: Cambridge Univ. Press, 1985.

[49] J. Bresenham, “A linear algorithm for incremental digital display of circular arcs,” *Commun. ACM*, vol. 20, no. 2, pp. 100–106, Feb. 1977.

[50] H. Dong, C. Qiu, D. K. Prasad, Y. Pan, J. Dai, and I.-M. Chen, “Enabling grasp action: Generalized quality evaluation of grasp stability via contact stiffness from contact mechanics insight,” *Mech. Mach. Theory*, vol. 134, pp. 625–644, 2019.

[51] M. Li, L. Zhang, Y. H. Zhou, T. Li and Y. Jiang, “EasyCalib: Simple and low-cost in-situ calibration for force reconstruction with vision-based tactile sensors,” *IEEE Robot. Autom. Lett.*, vol. 9, no. 9, pp. 7803-7810, 2024.

[52] M. Li, L. Zhang, T. Li, and Y. Jiang, “Learning gentle grasping from human-free force control demonstration,” *IEEE Robot. Autom. Lett.*, vol. 10, no. 3, pp. 2391–2398, Jan. 2025.